\documentclass[11pt, letterpaper]{arxiv}
\usepackage[all]{hypcap}
\usepackage[comma,numbers,sort,compress]{natbib}
\usepackage{hyperref}[citecolor=magenta]
\usepackage[capitalize,noabbrev]{cleveref}
\hypersetup{
    colorlinks = true,
    citecolor = {magenta},
}

\usepackage{microtype}
\usepackage{graphicx}
\usepackage{subfigure}
\usepackage{booktabs} 
\usepackage{subcaption}

\usepackage{xcolor}
\usepackage{colortbl}
\usepackage{algorithm}
\usepackage{algpseudocode}
\usepackage{setspace}

\usepackage{amsmath}
\usepackage{amssymb}
\usepackage{mathtools}
\usepackage{amsthm}

\usepackage{placeins}

\usepackage{fleqn, tabularx}

\usepackage{float}

\usepackage[most,skins,theorems]{tcolorbox}
\tcbset{
  aibox/.style={
    width=\linewidth,
    top=7pt,
    bottom=2pt,
    colback=rliableolive!13!white,
    colframe=black,
    colbacktitle=black,
    enhanced,
    center,
    attach boxed title to top left={yshift=-0.1in,xshift=0.15in},
    boxed title style={boxrule=0pt,colframe=white,},
  }
}
\newtcolorbox{AIbox}[2][]{aibox,title=#2,#1}

\usepackage{wrapfig}
\definecolor{lightblue}{rgb}{0.22,0.45,0.70}
\usepackage{fleqn, tabularx}

\definecolor{rliableolive}{HTML}{BBCC33}
\definecolor{rliableblue}{HTML}{77AADD}
\definecolor{rliablered}{HTML}{EE8866}

\usepackage{crossreftools}
\usepackage[suppress]{color-edits}

\usepackage{dsfont}
\usepackage{nicefrac}
\newtcolorbox{analysisbox}[1][]{
    enhanced jigsaw,
    colback=white,
    colframe=blue!75!black,
    fonttitle=\bfseries,
    boxsep=5pt,
    left=5pt,
    right=5pt,
    top=5pt,
    bottom=5pt,
    title=#1,
}
\definecolor{editInitialResponse}{RGB}{255, 235, 156} 
\definecolor{editBacktrack}{RGB}{0, 0, 139}
\definecolor{editRevisedResponse}{RGB}{255, 182, 193}

\usepackage{pifont}
\usepackage{soul}
\definecolor{highlightmistake}{RGB}{255, 179, 179} 
\definecolor{highlightcorrect}{RGB}{179, 255, 179}

\usepackage[capitalize,noabbrev]{cleveref}

\theoremstyle{plain}

\theoremstyle{definition}

\theoremstyle{remark}

\usepackage[textsize=tiny]{todonotes}
\usepackage{multirow}
\usepackage{enumitem}

\usepackage{amsmath,amsfonts,bm}

\def\eqref#1{Eq.~\ref{#1}}

\def\1{\bm{1}}

\DeclareMathAlphabet{\mathsfit}{\encodingdefault}{\sfdefault}{m}{sl}
\SetMathAlphabet{\mathsfit}{bold}{\encodingdefault}{\sfdefault}{bx}{n}

\renewcommand{\cal}{\mathcal}

\newcommand{\data}{\cal{D}}

\definecolor{darkblue}{rgb}{0, 0, 0.5}
\definecolor{promptbg}{RGB}{232,242,255}
\definecolor{promptframe}{RGB}{92,140,214}
\definecolor{evalbg}{RGB}{241,252,241}
\definecolor{evalframe}{RGB}{77,162,94}
\definecolor{solutionbg}{RGB}{255,246,232}
\definecolor{solutionframe}{RGB}{214,139,42}
\hypersetup{colorlinks=true, citecolor=darkblue, linkcolor=darkblue, urlcolor=darkblue}

\usepackage[textsize=tiny]{todonotes}

\definecolor{gainSbg}{HTML}{F1F6ED}
\definecolor{gainMbg}{HTML}{E7F1DF}
\definecolor{gainLbg}{HTML}{DDECCF}

\definecolor{lossSbg}{HTML}{FCF1F1}
\definecolor{lossMbg}{HTML}{F9E5E5}
\definecolor{lossLbg}{HTML}{F5D8D8}

\newcommand{\deltatag}[2]{%
  \nobreak\hspace{0.18em}%
  \raisebox{0.10ex}{%
    \tikz[baseline=(delta.base)]{%
      \node[
        fill=#1,
        draw=none,
        rounded corners=1.4pt,
        inner xsep=1.15pt,
        inner ysep=0.25pt,
        text height=1.35ex,
        text depth=0.20ex
      ] (delta) {\fontsize{5.5}{6.0}\selectfont #2};%
    }%
  }%
}

\newcommand{\gainS}[1]{\deltatag{gainSbg}{#1}}
\newcommand{\gainM}[1]{\deltatag{gainMbg}{#1}}
\newcommand{\gainL}[1]{\deltatag{gainLbg}{#1}}

\newcommand{\lossS}[1]{\deltatag{lossSbg}{#1}}
\newcommand{\lossM}[1]{\deltatag{lossMbg}{#1}}
\newcommand{\lossL}[1]{\deltatag{lossLbg}{#1}}

\newcommand{\grp}[1]{\multicolumn{1}{l}{\emph{#1}}}
\newcommand{\ind}[1]{\hspace{1.2em}#1}

\newtcolorbox{promptbox}[1]{
  enhanced,
  breakable,
  arc=2.2mm,
  boxrule=0.8pt,
  left=1.3mm,right=1.3mm,top=1.0mm,bottom=1.1mm,
  colback=promptbg,
  colframe=promptframe,
  colbacktitle=promptframe!34,
  coltitle=black,
  fonttitle=\bfseries,
  title={#1}
}

\newtcolorbox{evalbox}[1]{
  enhanced,
  breakable,
  arc=2.2mm,
  boxrule=0.8pt,
  left=1.3mm,right=1.3mm,top=1.0mm,bottom=1.1mm,
  colback=evalbg,
  colframe=evalframe,
  colbacktitle=evalframe!30,
  coltitle=black,
  fonttitle=\bfseries,
  title={#1}
}

\newtcolorbox{smallevalbox}[1]{
  enhanced,
  breakable,
  arc=2.2mm,
  boxrule=0.8pt,
  left=1.3mm,right=1.3mm,top=1.0mm,bottom=1.1mm,
  colback=evalbg,
  colframe=evalframe,
  colbacktitle=evalframe!30,
  coltitle=black,
  fonttitle=\bfseries,
  title={#1}
}

\newtcolorbox{solutionbox}[1]{
  enhanced,
  breakable,
  arc=2.2mm,
  boxrule=0.8pt,
  left=1.3mm,right=1.3mm,top=1.0mm,bottom=1.1mm,
  colback=solutionbg,
  colframe=solutionframe,
  colbacktitle=solutionframe!34,
  coltitle=black,
  fonttitle=\bfseries,
  title={#1}
}

\newcommand{\methodname}{{\texttt{PESTO}}}
\newcommand{\methodfullname}{\texttt{P}aper-\texttt{E}xtracted \texttt{S}urrogate \texttt{T}ask \texttt{O}ptimization}

\newcommand{\qalogo}{\textcolor{brown}{\textbf{(QA)}}}
\newcommand{\lglogo}{\textcolor{purple}{\textbf{(LG)}}}
\newcommand{\fologo}{\textcolor{magenta}{\textbf{(FO)}}}
\newcommand{\oelogo}{\textcolor{red}{\textbf{(OE)}}}

\title{Training LLMs to Guide Research by Studying AI Research Papers}

\author[1,2]{Yuxiao Qu}
\author[2]{David Acuna}
\author[2]{Jan Kautz}
\author[1,2]{Aviral Kumar$^*$}
\author[1]{Ruslan Salakhutdinov$^*$}

\affil[1]{Carnegie Mellon University}
\affil[2]{NVIDIA~~~~ ($^*$Equal advising)}

\correspondingauthor{%
yuxiaoq@andrew.cmu.edu. Work done during an internship at NVIDIA.\\
\textbf{Project Website:}
\textnormal{\url{https://cohenqu.github.io/pesto.github.io/}}\\
\textbf{Hugging Face:}
\textnormal{\url{https://huggingface.co/collections/CMU-AIRe/pesto}}
}

\begin{document}
\maketitle

\vspace{-0.2cm}

\begin{figure}[h]
\centering
\includegraphics[width=0.99\linewidth]{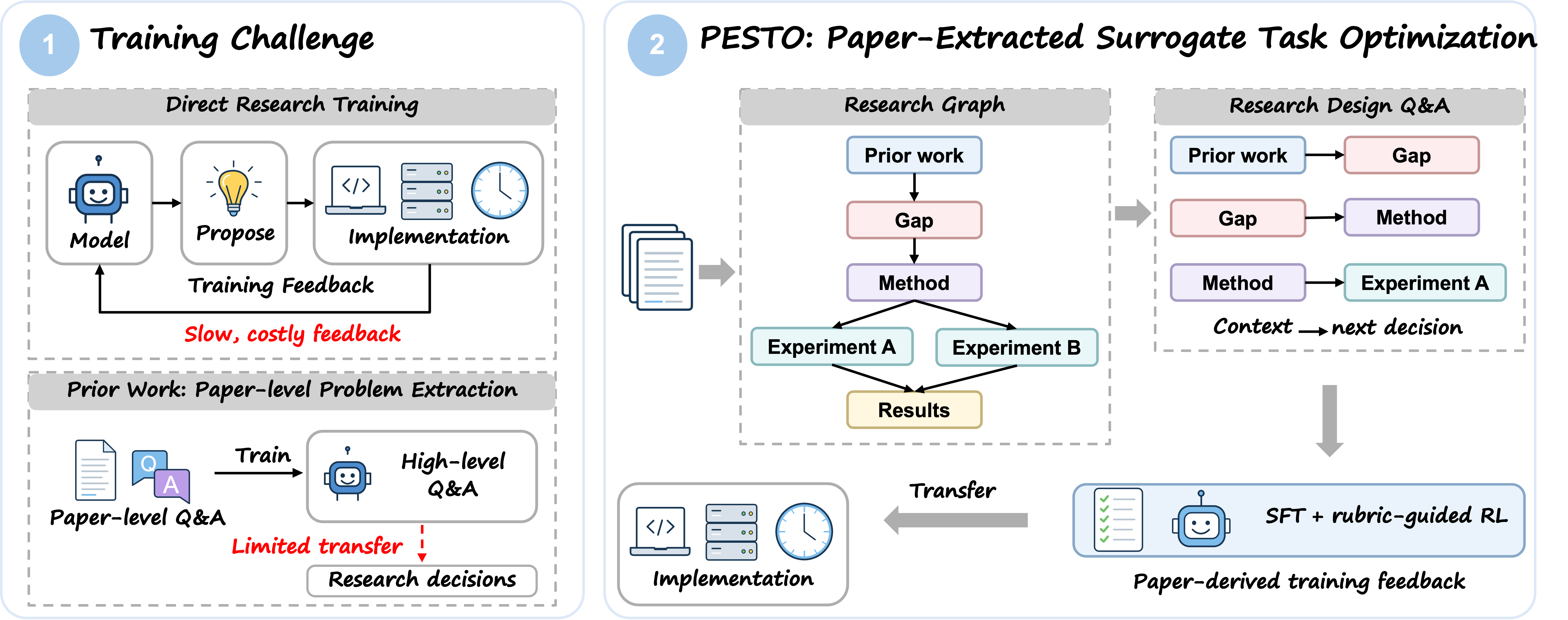}
\vspace{-0.1cm}
\caption{\footnotesize{
\textbf{Overview of Paper-Extracted Surrogate Task Optimization (\methodname{}) for training models to guide research.}
\textbf{Left:} Training directly in research environments requires slow, costly implementation and experimentation to obtain feedback. Prior paper-based approaches instead generate paper-level question--answer pairs for model training, but yield weaker downstream research guidance.
\textbf{Right:} \methodname{} represents each paper as a research dependency graph and uses connected components to construct focused research-decision tasks, such as identifying gaps, proposing methods, and designing experiments. We train on these tasks using SFT followed by rubric-guided RL. This paper-derived supervision improves downstream research guidance when proposals are implemented and evaluated, without using research execution as the training reward.
}}
\label{fig:teaser}
\end{figure}

{\absfont \textbf{Abstract:} Training language models to make progress on open-ended research problems is difficult because useful feedback is hard to predictably attribute to individual research decisions, such as proposing an idea, developing a method, or designing an experiment. Directly specifying rewards for such intermediate decisions can also become overly prescriptive, narrowing what counts as a promising strategy to make progress. In AI research, even obtaining sufficient reliable, not noisy feedback is quite expensive. We introduce \methodname{}, or ``Paper-Extracted Surrogate Task Optimization,'' an approach for improving a model's ability to provide research guidance by learning from focused research tasks from scientific papers. We decompose papers into connected \emph{decisions} such as identifying literature gaps, proposing methods, designing experiments, and interpreting results, and turn them into shorter-horizon problems with criterion-level rubric rewards. Applying this construction across many papers makes individual decisions easier to evaluate while drawing supervision from a broad range of published research approaches. We train a 27B-parameter model with SFT followed by RL on tasks derived from ICML, ICLR, NeurIPS, and arXiv papers on AI/ML. Training improves performance on held-out research tasks and transfers to more open-ended settings where proposed ideas need to be implemented and evaluated. \methodname{} improves downstream research outcomes and shows qualitative evidence of broader exploration. In a case study, it develops an extension that improves upon the reproduced baseline of an ICML 2026 oral paper excluded from our training corpus.}

\vspace{-0.01cm}
\section{Introduction}
\label{intro}
\vspace{-0.1cm}

Training with reinforcement learning (RL) has made large language models (LLMs) increasingly capable of solving hard problems in domains such as math and coding. A natural next step is to train models to make progress on more open-ended research problems, such as AI research, 
where the model must formulate research questions, explore alternative hypotheses and methods, and revise its direction as experimental evidence accumulates
~\citep{lu2024ai, lyu2026mls, lyu2026fantastic}. 
In principle, research can be posed as a long-horizon task, where the model makes a sequence of decisions and learns from the resulting outcomes.
In domains such as coding, tasks often have well-defined correctness criteria, candidate solutions can be evaluated quickly using executable tests, and even intermediate evaluations of tests provides valuable feedback to guide the policy. In AI research, even when the evaluation metric is well-defined, obtaining feedback on a proposed direction may require substantial implementation and experimentation, with multiple rounds of revision as results emerge. Outcomes can also be noisy and depend on several decisions made in the process, so a failed experiment does not necessarily imply that the underlying research direction or a particular design choice was poor. Collecting enough feedback to learn effective research strategies can therefore become prohibitively expensive, particularly when individual trajectories span multiple days.

An alternative approach is to provide direct supervision on individual segments of a long trajectory, but this raises a different problem: \emph{what should count as a good next step?} Hand-designing detailed rewards or rubrics over a research process lasting one or two weeks requires specifying what promising research should look like. This is particularly difficult in research, where several different approaches may be worth pursuing and their value is often unknown until they are tried fully~\citep{si2026towards}. If the supervision becomes too prescriptive, RL may concentrate the model on approaches that match these criteria while discouraging other useful directions~\citep{chen2026does,lanchantin2025diverse}. We therefore need a source of scalable supervision for individual research decisions that does not require executing every proposed idea or prescribing a single path in advance.

To address this for the domain of AI research, we introduce a training phase built from focused research-decision tasks extracted from scientific literature on the web. Our key observation is that a completed paper connects many of the same decisions a model must make when tackling an open-ended research problem: identifying a gap, formulating a problem, proposing a method, designing experiments, and interpreting their results. We use these connections to construct shorter-horizon tasks in which part of a paper provides the current research context and the model must propose an appropriate next step. Notably, none of the problems we create involve actually implementing the paper per se, but they imbue the model with an understanding of various aspects of research. Narrowing each task makes the individual decision easier to evaluate and train, while constructing a diversity of tasks and supervisions across many papers exposes the model to a broad range of ideas and research approaches. We generate criterion-level rubrics for each task and refine them using responses from multiple models to remove trivial or brittle criteria. We then train on these tasks with RL, using rubrics as reward. We call this approach \methodname{}, or ``\methodfullname{}''. These paper-derived rewards provide scalable surrogate supervision rather than causal credit assignment over executed research trajectories, and can complement subsequent execution-based training when an environment and sufficient compute are available.

We train a 27B-parameter model with \methodname{} on tasks derived from ICML, ICLR, NeurIPS, and arXiv AI papers. The central question is whether training on these short-horizon surrogate decisions transfers to research settings that are substantially more open-ended than the training tasks themselves. We find that RL not only improves performance on held-out research questions, but also improves downstream outcomes when the model's proposals are implemented and evaluated. These gains extend from small, code-level research changes to broader project-level idea generation, where \methodname{} explores a wider range of approaches. Finally, we use \methodname{} to propose and iteratively refine an extension of a recent, unseen ICML 2026 oral paper, obtaining a distinct method that improves upon the reproduced results of the original paper. Our contributions are a framework for turning scientific papers into trainable research-decision problems and, more importantly, execution-grounded evidence that training on these short-horizon surrogate tasks can improve research guidance in substantially more open-ended settings, without using research execution as the training reward. We further examine training efficiency, alternative paper-derived supervision, task construction, and rubric validity in dedicated analyses in Sections \ref{exp:downstream_baseline_comparisons}–\ref{sec:independent-assessment}.

\vspace{-0.2cm}
\section{Related Work}
\vspace{-0.1cm}

\textbf{AI for research.} Recent systems use language models to automate research workflows, from literature retrieval and idea generation to experiments and manuscript writing~\citep{lu2024ai,yamada2025ai}, or iteratively generate and test hypotheses around researcher-specified goals~\citep{gottweis2026accelerating,feng2026internagent}. Evaluation spans proposal assessments on reference papers or expert judgments~\citep{qiu2025ai,chen2026measuring,chen2026ideation} and execution-grounded benchmarks of paper replication, machine-learning systems improvements~\citep{starace2025paperbench,lyu2026mls,si2026towards,kirgis2026can}. Complementary work uses scientific literature to supervise document understanding and structured research relations~\citep{wadden2025sciriff,wu2026intern}, idea and hypothesis generation~\citep{li2024ldc,o2025sparks,fan2026deepinnovator}, and the reconstruction of proposals and tool-using trajectories~\citep{wang2026learning,zhao2026agentic}. 
Most related to us, GIANTS trains models to anticipate a paper's core insight from its parent papers~\citep{he2026giants}; ResearchBench and MOOSE-Star decompose discovery into inspiration retrieval and hypothesis composition tasks~\citep{liu2026researchbench,yang2026moose}. Closest to our setting, \citet{goel2025training} extract research goals and grading criteria to train research-plan generation, while concurrent work PaperGym trains models to generate complete research plans from a paper’s goals and background~\citep{wang2026papergym}. Section~\ref{sec:exps} compares RL on PaperGym and PESTO data using the same backbone and matched compute. Our paper addresses a complementary question: whether training on paper-derived surrogate tasks improves research outcomes when the resulting proposals are implemented, executed, and revised using experimental feedback.
Building on paper-derived rubric supervision, we organize training around individual research decisions using paper dependency graphs. Not only does our model improve its rubric score on a held-out set, but doing so also improves downstream open-ended research, when paired with execution in the loop.

\textbf{Rewards and diversity in open-ended generation.} 
Progress in open-ended research requires rewarding diverse ideas, hypotheses, and approaches, a desideratum shared with creative writing. Prior work learns rewards from preferences over creative outputs~\citep{li2026rewardingcreativityhumanalignedgenerative} and combines quality preferences with response rarity or distinctiveness~\citep{lanchantin2025diversepreferenceoptimization,chung2025modifyinglargelanguagemodel}. However, applying these methods to scientific research is difficult: preferences over a proposal's presentation or plausibility may not reflect its scientific value, which is often revealed after substantial execution.  Beyond overall preferences and distinctiveness, rewards can assess specific answer aspects through explicit criteria. For tasks without automatic verifiers, prompt-specific rubrics and checklists supply criterion-level rewards~\citep{gunjal2026rubrics,viswanathan2026checklists}, document-based pipelines synthesize question-answer-rubric triples~\citep{bhattarai2026rubric,li2026ares}, and adaptive methods refine or evolve criteria during optimization~\citep{zhang2026chasing,shen2026rethinking,wang2026serposelfevolvingrubricpolicy}. Related efforts assess research ideas without execution: EvoIdeator combines checklist-grounded rewards with actionable feedback~\citep{sauter2026evoideator}, while \citet{tong2026ai} use citation-based community preferences to train a research-idea judge and generation policy. Optimizing these signals risks exploiting evaluator weaknesses to increase reward without improving scientific quality~\citep{gao2023scaling,mahmoud2026reward}, and concentrating on a narrow set of rewarded responses, reducing the diversity needed for open-ended exploration~\citep{lanchantin2025diversepreferenceoptimization,chung2025modifyinglargelanguagemodel}.  Our approach addresses the diversity challenge through the construction of the training tasks. Using logical dependencies between paper statements, we construct focused questions about individual research decisions. Applying this construction across papers brings different approaches to related decisions into a shared task structure. This design aims to retain the breadth of scientific literature while providing focused questions that can be optimized with rubric rewards.

\vspace{-0.1cm}
\section{\methodname{}: From Papers to Trainable Research Problems}
\vspace{-0.1cm}
\label{sec:method}



\begin{figure}[t]
\centering
\vspace{-0.4cm}
\includegraphics[width=0.99\linewidth]{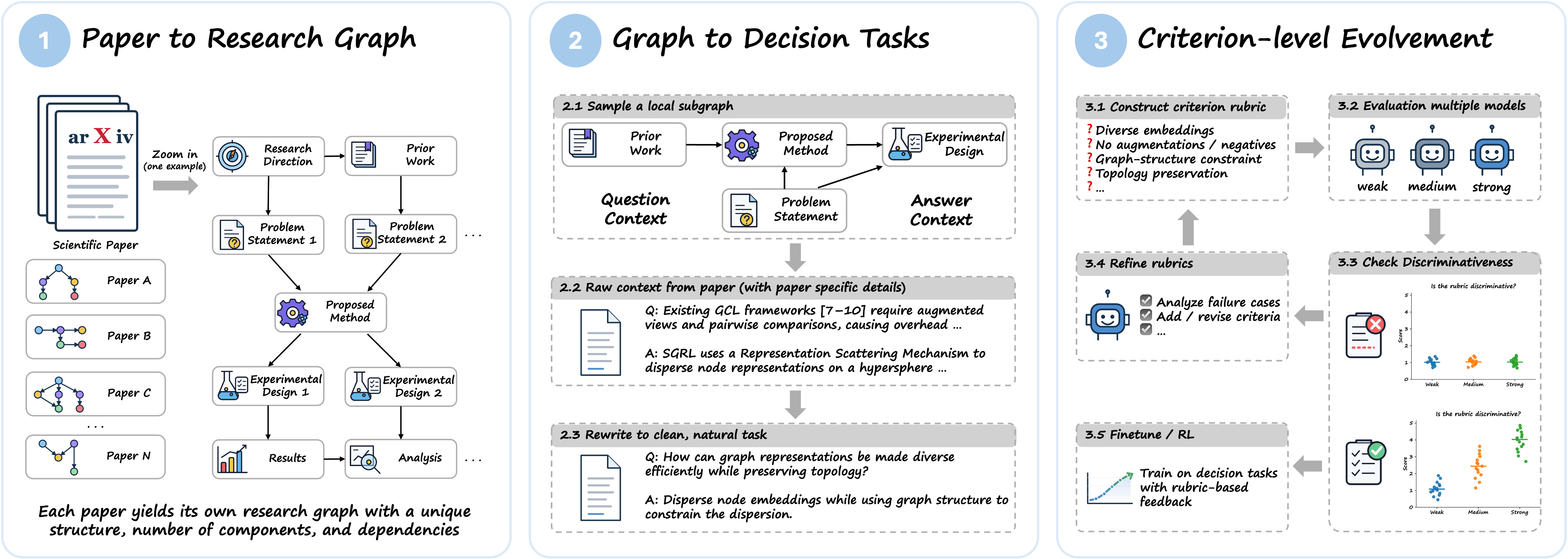}
\vspace{-0.2cm}
\caption{\footnotesize \textbf{Overview of \methodfullname{} (\methodname{}).} (1) Papers are represented as research graphs. (2) Selected nodes supply question context and reference-answer evidence, rewritten into self-contained research-decision tasks. (3) Reference answers support rubrics, refined with multiple models' responses to better distinguish answer quality. Question-rubric pairs provide reinforcement learning rewards.}
\label{fig:method_overview}
\vspace{-0.3cm}
\end{figure}

Our goal is to train models to give better research directions: given the current findings in a research project, what should be tried next? In principle, we could train models by letting them propose ideas, execute and refine them, and learn from their eventual consequences. In practice, experiments are slow and expensive, particularly in AI. Outcomes also provide weak feedback on the decisions that led to them: a negative result may still be useful if it rules out an explanation or suggests a next step. Scientific papers offer another source of training data. They contain many of the \textbf{\emph{research decisions}} we want models to learn: identifying gaps, proposing methods, designing experiments, and interpreting results. Training to predict paper text, however, does not directly train these decisions, as we also show empirically. Papers present finished research rather than each decision along the way, and typically describe only the approach ultimately pursued. We therefore turn papers into explicit research questions. Each task presents the information available at some point in a paper and asks the model to make a research decision, while later parts of the paper provide evidence for evaluating it. Across many papers, this exposes the model to different approaches to related research problems.

As shown in Figure~\ref{fig:method_overview}, we break each paper into components such as prior work, limitations, methods, etc., and record their dependencies. We use these components to construct self-contained research questions and answers, then turn each answer into evaluation criteria. We refine these criteria using responses from several models to remove vague or brittle requirements. Finally, we train with RL using the ratio of satisfied criteria as reward, akin to standard rubric-based RL. This provides scalable feedback on individual research decisions without executing a full research project for each training example. We next describe the paper corpus, task and rubric construction, and training procedure.

\vspace{-0.3cm}
\subsection{Training And Evaluation Corpora}
\vspace{-0.1cm}
\label{sec:method:corpus}

We combine two complementary {training} sources, both restricted to papers published in 2024-2025. First, we collect 1,625 oral or spotlight papers from ICLR, ICML, and NeurIPS conferences as an initial source of research-decision tasks. We then supplement this set with arXiv papers to increase the number and variety of research examples.
\begin{figure}[t]
\centering
\vspace{-0.3cm}
\includegraphics[width=0.99\linewidth]{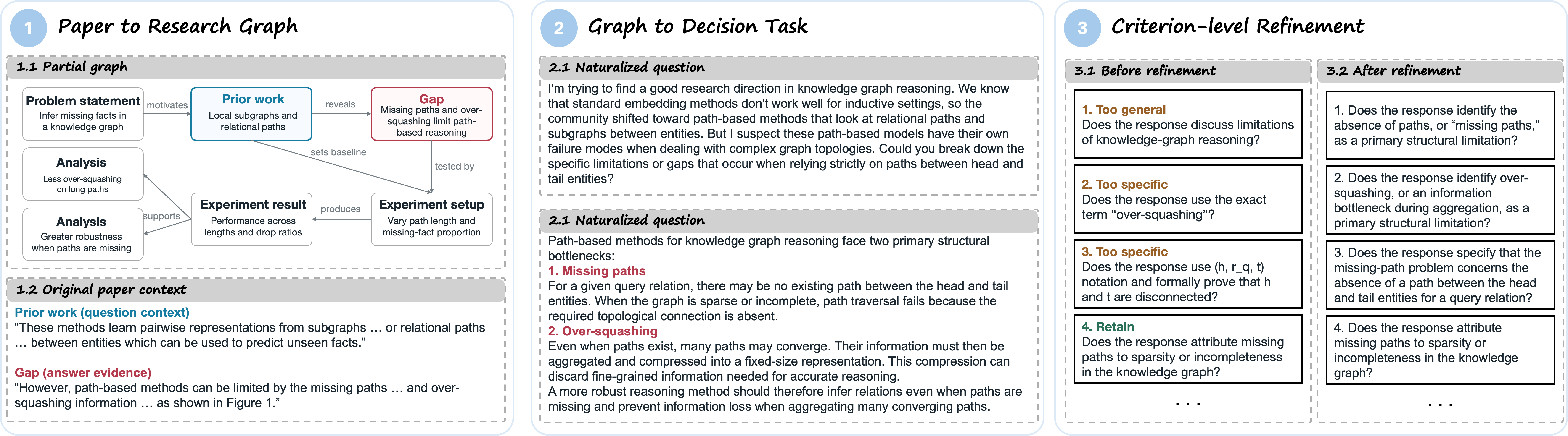}
\vspace{-0.1cm}
\caption{\footnotesize{\textbf{A research-decision task derived from KnowFormer~\citep{liu2024knowformer}.} (1) The partial research graph links prior work on path-based knowledge-graph reasoning to the identified gap. The prior-work and gap nodes provide question context and a reference answer, respectively. (2) Selected passages are rewritten as a self-contained question about structural limitations and a reference answer identifying missing paths and over-squashing. (3) Rubric refinement replaces an overly general criterion or brittle terminology with checks of technical content, retaining a valid criterion on graph sparsity and incompleteness.}}
\label{fig:paper-dag-partial}
\vspace{-0.3cm}
\end{figure}
The arXiv candidate pool spans nine categories (\texttt{cs.LG}, \texttt{cs.AI}, \texttt{cs.CL}, \texttt{cs.CV}, \texttt{cs.NE}, \texttt{cs.RO}, \texttt{cs.IR}, \texttt{cs.MA}, and \texttt{stat.ML}). After excluding surveys, duplicates of the curated conference set, and near-duplicate titles, approximately 269,000 candidates remain. To select a manageable training corpus, we rank these papers using a weighted combination of citation impact, venue, author citation impact, content similarity, and recency:
\begin{align}
   s(p)=.40s_{\mathrm{cohort}}+.20s_{\mathrm{venue}}+.15s_{\mathrm{author}}
       +.20s_{\mathrm{semantic}}+.05s_{\mathrm{recent}}.
  \label{eq:corpus-score} 
\end{align}

\begin{wrapfigure}{r}{0.48\textwidth}
\vspace{-0.6cm}
\centering
\includegraphics[width=0.96\linewidth]{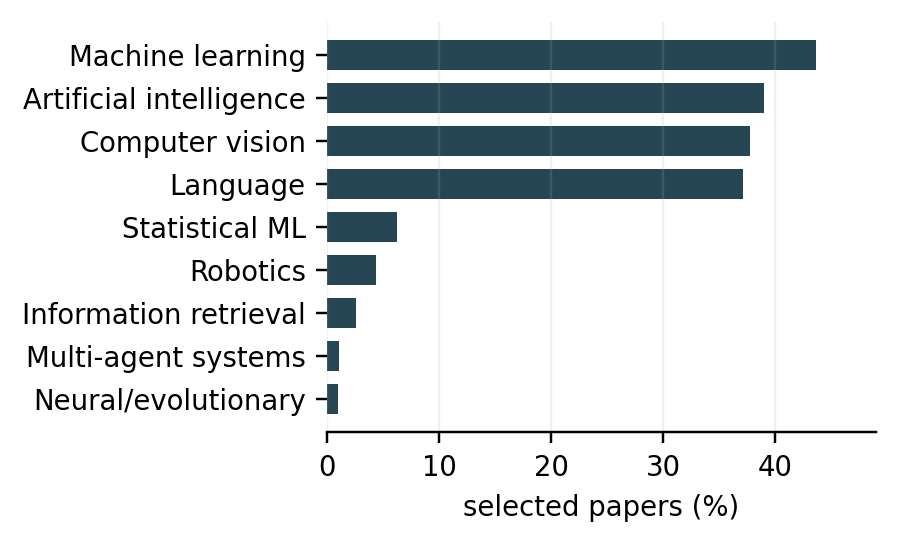}
\vspace{-0.4cm}
\caption{\footnotesize{\textbf{Domain coverage of the selected 10,000-paper corpus.} The corpus includes papers from all nine arXiv categories. Papers can have multiple category labels, so percentages need not sum to 100\%.}}
\label{fig:coverage}
\vspace{-0.3cm}
\end{wrapfigure}
Here, $s_{\mathrm{cohort}}$ is a paper's citation percentile within its publication-month cohort, reducing the advantage of older papers. Motivated by citation-normalization work~\citep{radicchi2008universality}, we normalize by publication time within the broader machine-learning pool, but not by field. The remaining terms capture venue tier, author impact via $h$-indices~\citep{hirsch2005index}, similarity to the curated conference-paper centroid in scientific-document embedding space~\citep{cohan2020specter}, and recency. The weights are heuristic: we place the greatest weight on cohort-normalized citations, equal secondary weight on venue and content similarity, and a smaller weight on recency. This score is neither intended as a measure of research quality nor a uniquely correct ranking method, but a practical heuristic for constructing a training corpus with broad coverage. We retain the highest-ranked arXiv papers and report their domain coverage in Figure~\ref{fig:coverage}.

\textbf{Held-out test set.} We use 221 ICLR 2026 papers with \emph{Oral} ratings as our held-out evaluation set. We cross-check these papers against our training corpus and remove matching records.

\vspace{-0.2cm}
\subsection{Turning Papers Into Question-Rubric Tuples}
\label{sec:method:construction}
\vspace{-0.1cm}

\begin{figure}[h]
  \centering
  \begin{minipage}[t]{0.45\linewidth}
    \vspace{0pt}
    \centering
    \includegraphics[width=\linewidth]{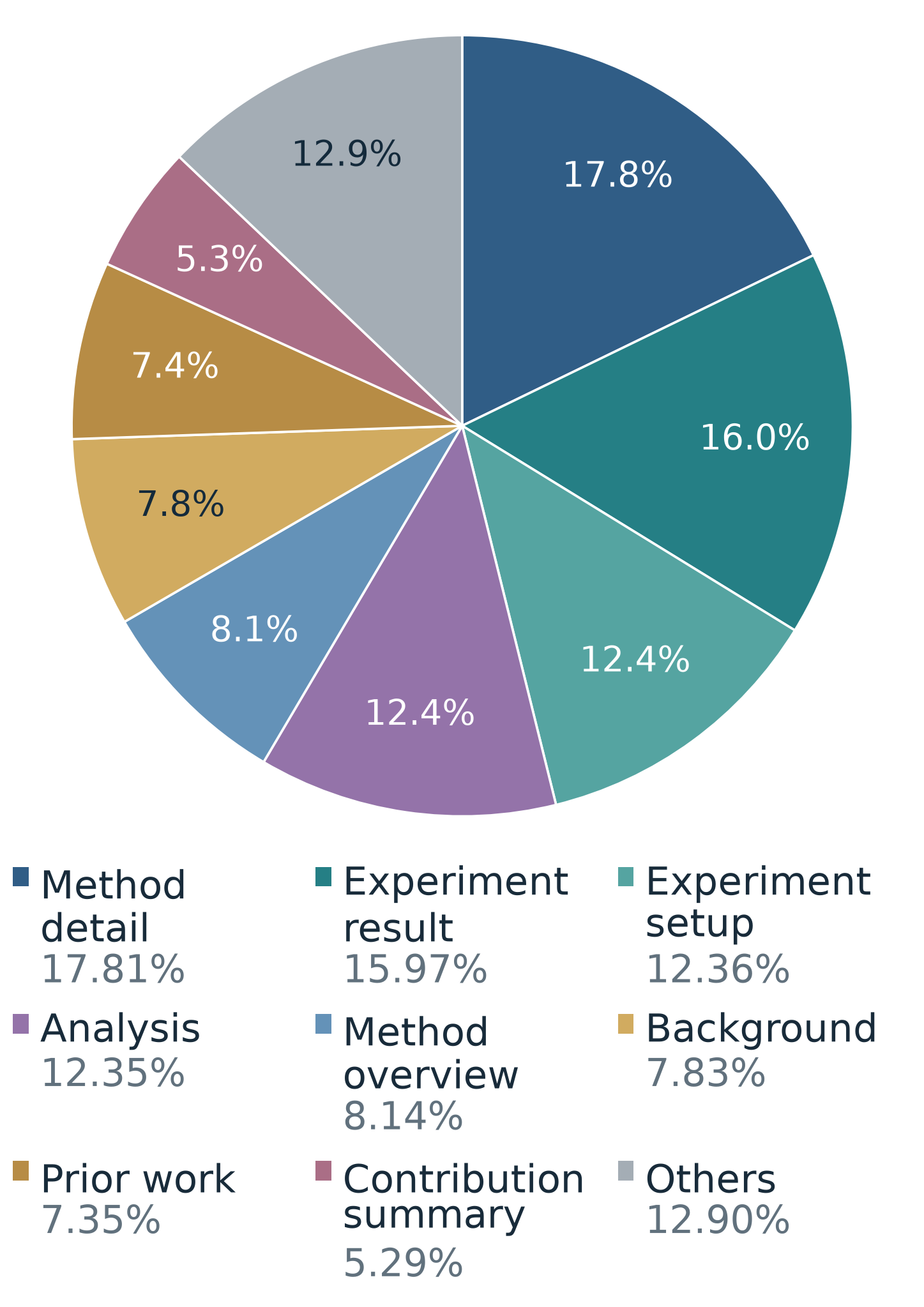}
    \vspace{-0.7cm}
    \caption{
      \footnotesize{\textbf{Semantic roles in paper graphs.}
      Node distribution across the corpus.
      Roles below 5\% form \emph{Others}: gap,
      motivation, problem statement, limitation,
      key insight, future direction, and hypothesis.}
    }
    \label{fig:node-role-distribution}
  \end{minipage}\hfill%
  \begin{minipage}[t]{0.45\linewidth}
    \vspace{0pt}
    \centering
    \includegraphics[width=\linewidth]{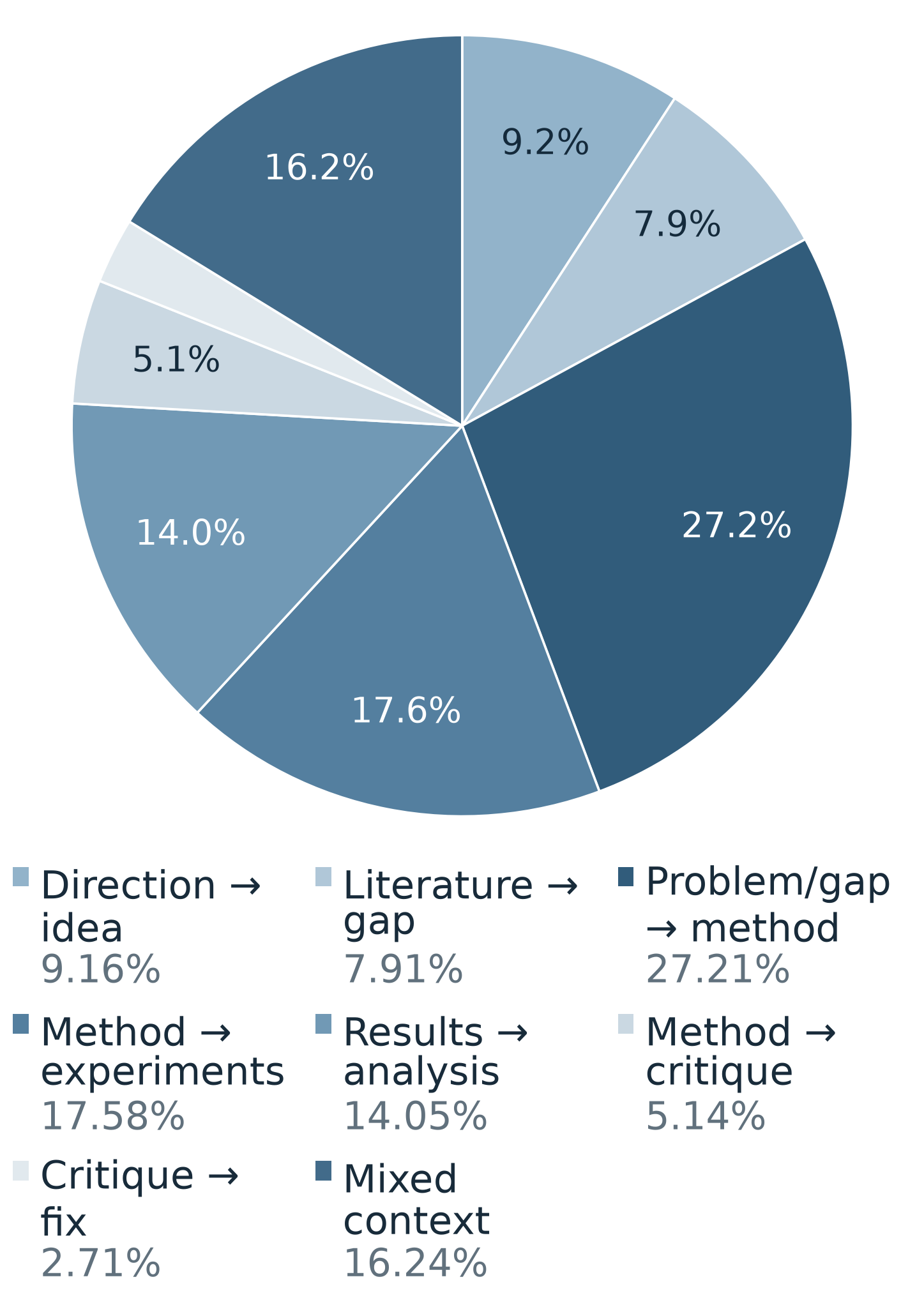}
    \vspace{-0.7cm}
    \caption{\footnotesize{
      \textbf{Problem type distribution.}
      The training corpus is well spread across question types.}
    }
    \label{fig:question-type-distribution}
  \end{minipage}
  \vspace{-0.3cm}
\end{figure}

\textbf{From papers to dependency graphs.} To construct research tasks, we identify each paper's components and dependencies. We convert each paper PDF into Markdown using \emph{gemini-3-flash-preview} for affordable multimodal parsing at corpus scale while preserving equations, tables, and figure descriptions. We use \emph{gemini-3.1-pro-preview} for subsequent stages, including graph construction, question-answer generation, rubric generation and refinement. We then split the Markdown file into sections and represent each section as a node in a directed acyclic graph. Each node contains the corresponding passage from the paper. Drawing on previous work on identifying the functions of passages in scientific papers~\citep{liakata2010zones,yang2018scidtb}, we assign a label to each node describing its \emph{role} in the paper, such as motivation, method idea, method detail, experimental result or limitation. The edges in this dependency graph record their logical dependencies. 
Figure~\ref{fig:node-role-distribution} shows the label distribution. Figure~\ref{fig:paper-dag-partial} provides an example of this construction using \emph{KnowFormer}~\citep{liu2024knowformer}. The partial graph in panel~1.1 connects prior work on path-based knowledge-graph reasoning to its limitations, experimental setup, results, and analysis. Panel~1.2 shows the paper passages associated with the prior-work and gap nodes, which supply the context and answer evidence for the example task.
\textbf{Paper graphs $\rightarrow$ question-answer pairs.} We select graph nodes as question context and reference-answer evidence. Predefined rules map node roles to research decisions, such as identifying gaps from prior work or designing experiments from a method. In the \emph{KnowFormer} example (Figure~\ref{fig:paper-dag-partial}, panels~1-2), the \emph{literature\_to\_gap} rule selects the blue prior-work node as question context and its direct child, the red gap node, as answer evidence. The question asks which structural limitations remain in path-based knowledge-graph reasoning, and the reference answer identifies missing paths and over-squashing. We also construct mixed-context pairs using four cross-stage selection rules, extending coverage beyond standard research operations. Appendix~\ref{app:pair-construction} gives the deterministic selection procedure. Figure~\ref{fig:question-type-distribution} shows the distribution of pair types among the final training questions. 

Table~\ref{tab:knowformer-snapshot} illustrates this construction using a
method-to-experiments task derived from KnowFormer. Method nodes provide
the architectural context for the question, while experimental passages
provide reference evidence for evaluating the proposed experimental design.

\begin{table}[t]
    \centering
    \small
    \setlength{\tabcolsep}{5pt}
    \renewcommand{\arraystretch}{1.12}
    \caption{
        \textbf{A paper-derived task with rubric refinement.}
        KnowFormer task \texttt{p012} turns a method description into an
        experimental-design question. The question, reference answer, and
        two representative criteria are abbreviated. Bold text highlights
        the revised requirements.
    }
    \label{tab:knowformer-snapshot}
    \begin{tabularx}{\linewidth}{@{}
        >{\raggedright\arraybackslash}p{0.19\linewidth}
        >{\raggedright\arraybackslash}X@{}}
        \toprule
        \textbf{Stage} & \textbf{KnowFormer example} \\
        \midrule

        Selected components
        & Method descriptions supply question context; experimental setup
          and results supply reference evidence. \\
        \addlinespace[3pt]

        Generated question
        & \emph{A graph-reasoning model uses separate query and value
          message-passing functions and an approximate attention kernel.
          Which experiments and ablations would test its performance and
          the contributions of these components?} \\
        \addlinespace[3pt]

        Reference answer
        & Compare against baselines; separately remove the query
          and value functions; compare approximate and exact attention;
          test robustness when reasoning paths are missing. \\
        \addlinespace[3pt]

        Original rubric
        & (i) Propose ablations of architectural components.
          \newline
          (ii) Substitute the kernel (e.g., with full-exponential or
          random-feature alternatives) to assess the Taylor approximation
          trade-off. \\
        \addlinespace[3pt]

        Refined rubric
        & (i) Propose ablations that \textbf{separately remove the query
          and value functions}.
          \newline
          (ii) \textbf{Compare against the full-exponential (exact softmax)
          kernel} to measure the approximation's accuracy/performance
          trade-off. \\
        \addlinespace[3pt]

        Training signal
        & A judge scores each criterion independently; the reward is the
          fraction of the ten criteria satisfied by the response. \\

        \bottomrule
    \end{tabularx}
\end{table}

\textbf{Question generation and rubric refinement.} We then prompt an LLM to rewrite each question and reference answer, preserving technical content while removing paper self-reference and citation-dependent phrasing (Figure~\ref{fig:paper-dag-partial}, panel~2.2). We then generate ten independently judgeable binary criteria from the reference answer, following prior work on reference-based rubrics for RL \citep{shao2025dr}. LLM-generated grading schemes and model-based judges have also been used for rubric-guided learning in mathematical proof generation~\citep{qu2026qed}. We similarly use rubrics as tractable surrogate feedback, rather than an exhaustive characterization of scientifically valid answers. Our execution-based evaluations test whether learning from this feedback transfers beyond rubric scores.

A major challenge is determining whether the generated rubrics support effective RL without running RL for every design choice. We use responses from Claude Opus 4.8, OpenAI o4-mini, and Gemini 3.1 Pro Preview on these tasks. We score these responses with the generated rubrics and refine the criteria based on their pass patterns: we retain criteria that distinguish responses, make universally passing criteria more specific using the reference answer, and repair brittle requirements in criteria that all models fail. Figure~\ref{fig:paper-dag-partial}, panel 3, shows several examples. A general check for discussing limitations becomes a specific check for identifying missing paths; an exact-term requirement for ``over-squashing'' is broadened to accept an explanation of the underlying information bottleneck; and a notation-and-proof requirement becomes a check for explaining why no path exists between the query entities. A criterion linking missing paths to graph sparsity is retained unchanged. We measure the effect of these refinements by re-scoring the same frozen responses. Each response receives the fraction of rubric criteria it satisfies: $R(x,y,r)=\frac{1}{|r|}\sum_{c\in r}
  \mathbf{1}\!\left[J(x,y,c)=\textsc{yes}\right],$
 $x$ is the question, $y$ the response, $r$ the rubric, $J$ the judge.

Returning to Table~\ref{tab:knowformer-snapshot}, all three calibration
responses satisfy each of the two original criteria shown. The refined
rubric makes separate query and value ablations explicit and requires an
exact-softmax comparison to assess the attention approximation. These
revisions specify the components and comparison needed in the proposed
experimental design.

\begin{table}[t]
\centering
\vspace{0.2cm}
\caption{\footnotesize \textbf{Baseline rubric scores by research decision.}
Mean rubric scores are higher for literature gaps than for experiment design or idea development across all three models.}
\resizebox{\linewidth}{!}{%
\begin{tabular}{@{}l c c c c@{}}
\toprule
\textbf{Model} &
\textbf{Literature $\rightarrow$ gap} &
\textbf{Problem/gap $\rightarrow$ method} &
\textbf{Method $\rightarrow$ experiments} &
\textbf{Direction $\rightarrow$ idea} \\
\midrule
Claude Opus 4.8
& \textbf{61.9\%}
& \textbf{54.6\%}
& \textbf{48.2\%}
& \textbf{50.1\%} \\
Gemini 3.1 Pro Preview
& 45.2\%
& 47.7\%
& 36.9\%
& 36.4\% \\
OpenAI o4-mini
& 41.0\%
& 40.2\%
& 29.8\%
& 29.0\% \\
\bottomrule
\end{tabular}%
}
\vspace{-0.3cm}
\label{tab:baseline_by_task}
\end{table}

\textbf{Final dataset.}
After filtering invalid records, our training corpus contains {336,840 question-rubric records from 10,596 papers}, drawn from 2024-2025 sources in Section~\ref{sec:method:corpus}. Related questions are associated with an average of 2.18 reference answers as detailed in Appendix~\ref{app:answer-multiplicity}, providing corpus-level answer multiplicity while retaining a separate rubric for each record. Our held-out ICLR 2026 evaluation set contains {221 papers and 3,964 question variants} with rubrics. Upon publication, we will release both datasets, including paper graphs, question-answer pairs, and refined rubrics. 

Table~\ref{tab:baseline_by_task} reports mean rubric scores for four types of research decisions. All three proprietary models shown score higher on identifying literature gaps and developing methods than on designing experiments or developing ideas from research directions, indicating varying difficulty across capabilities. Table~\ref{tab:pesto_performance} reports baseline performance, measured by \emph{the mean rubric score}: the mean fraction of rubric criteria satisfied. The tasks remain challenging: across 3,964 scored evaluation problems, Claude Opus 4.8 satisfies every criterion on only 12.5\% and none on 8.3\%. The Qwen3.6-27B base model satisfies every criterion on 6.9\% and none on 15.3\%, leaving substantial room for improvement.

\vspace{-0.3cm}
\subsection{Supervised fine-tuning and rubric-guided reinforcement learning}
\vspace{-0.1cm}
\label{sec:method:training}

Following prior work combining supervised fine-tuning with rubric-guided RL~\citep{qu2026qed}, we initialize the base policy from Qwen3.6-27B~\citep{qwen3.6-27b} and train in two stages. We first perform SFT on questions and reference answers rewritten by the Qwen base model from one half of the training papers, then apply rubric-guided RL to the other half. The two halves are disjoint, with all papers in the curated high-quality oral subset from NeurIPS, ICML, and ICLR assigned to the RL portion. For RL, we use an asynchronous implementation of CISPO~\citep{chen2025minimax} with an FP32 LM head~\citep{khatri2026art}, sampling eight responses for each of 32 questions per batch. Each response receives the fraction of audited rubric criteria it satisfies as its reward. We normalize rewards within each group and apply clipped importance weights to account for differences between the rollout and trainer policies. We use gpt-oss-20B as the judge for online rewards and Gemini 3.1 Pro Preview for held-out evaluation. During RL, reference answers influence training only through the generated rubrics. Appendix~\ref{app:rl-training-details} gives the objective and the full training and judging configuration.
\vspace{-0.3cm}
\section{Experimental Evaluation}
\label{sec:exps}
\vspace{-0.1cm}

The goal of our experiments is to test whether training on research tasks derived from papers improves a model's ability to guide research by proposing ideas, designing experiments, and analyzing results. We organize our evaluations along a progression of increasing {scope of research decisions delegated to the model}: from answering specific research questions similar to those encountered during training, to making research decisions within a narrowly prescribed implementation scope, all the way to developing research extensions of a paper, end to end. As this scope increases, our evaluation correspondingly shifts from directly assessing the quality of the model's outputs to measuring the downstream outcomes of the model's decisions. Concretely, we consider four evaluation settings.

\textbf{(1)} \emph{Question answering \textcolor{brown}{\textbf{(QA)}}:} The model answers a specific research question given part of a paper's context, such as identifying a gap, proposing a method or experiment, and analyzing results. These questions are analogous in form to those in our training set, but are constructed from held-out papers. We directly evaluate the quality of the model's response using criterion-level rubrics.

\textbf{(2)} \emph{Local guidance \textcolor{purple}{\textbf{(LG)}}:} The model is given a high-level research objective, typically reducing loss or improving efficiency, and a narrow implementation scope (e.g., modifying only the neural-network layers in a single file). Because the objective is directly measurable, we evaluate the model through the score achieved after implementing its proposal, using each benchmark’s scoring rule. We study this setting on several tasks from the MLS-Bench~\citep{lyu2026mls} and NatureBench~\citep{wang2026naturebench} benchmarks.

\textbf{(3)} \emph{Research toward a fixed objective \textcolor{blue}{\textbf{(FO)}}:} This setting expands upon \textbf{(2)} by retaining a measurable objective while substantially broadening the space of approaches available to the model. Rather than making decisions within a narrowly prescribed implementation scope, the model can choose which research directions to pursue and which components of the system to modify in order to improve some target metric/score that we wish to optimize. We study two tasks: language-model pretraining with nanoGPT and math post-training of small LLMs with GRPO~\citep{si2026towards}. We evaluate both the efficacy of the resulting approaches on the target objective and the diversity of research approaches the model discovers.

\textbf{(4)} \emph{Open-ended paper extension \textcolor{red}{\textbf{(OE)}}:} Finally, we ask the model to attempt the ``next paper'' building on existing work. Starting from a full paper and its codebase, the model is given freedom to  identify a limitation worth addressing, formulate a proposed extension, design experiments, and use the resulting evidence to refine its proposal. This setting connects gap identification, method design, experimental planning, and evidence-driven revision within the supplied paper's codebase and evaluation framework. We study this setting using AI Engram~\citep{kwon2026ai}, an ICML 2026 oral paper that was excluded from our training set, with a fixed executor that selects among the model's proposals and carries out the corresponding implementation and experiments. We selected this paper in part because its experiments can be executed substantially more quickly (i.e., a few hours) than those of many other ICML 2026 oral papers.

\begin{table}[t]
\centering
\caption{\footnotesize
\textbf{Performance of \methodname{} under the \qalogo{} setting.} Parentheses show differences from Qwen3.6-27B base. Green/pink indicates gains/losses; darker shading marks larger absolute changes ($<4$, $4$--$<8$, $\geq8$ points). Data-matched RL-only uses the full \methodname{} corpus; compute-matched RL-only uses \methodname{}'s total SFT + RL training-compute budget. The PaperGym-data baseline shares \methodname{}'s SFT checkpoint and RL recipe, with matched training compute, and uses PaperGym data for the RL stage. \methodname{} exceeds this baseline by 5.27\%. Bold marks the highest score in each column.}
\resizebox{\linewidth}{!}{%
\begin{tabular}{@{}l c c c c c c | c@{}}
\toprule
\textbf{Model} &
\textbf{Dir.$\to$Idea} &
\textbf{Lit.$\to$Gap} &
\textbf{Gap$\to$Meth.} &
\textbf{Meth.$\to$Exp.} &
\textbf{Res.$\to$Anal.} &
\textbf{Mixed} &
\textbf{Avg. rubric score} \\
\midrule

\grp{API models}
& & & & & & & \\

\ind{GPT-5.5}
& 41.12 & 58.87 & \textbf{58.05} & 40.17
& 52.54 & 51.06 & 52.65 \\

\ind{Gemini 3.5 Flash}
& 39.88 & 53.10 & 51.45 & 43.47
& 50.42 & 49.25 & 49.15 \\

\ind{Gemini 3.1 Pro}
& 36.41 & 45.20 & 47.69 & 36.91
& 46.97 & 42.51 & 44.45 \\

\ind{Claude Opus 4.8}
& \textbf{50.07} & \textbf{61.89} & 54.62 & 48.22
& 48.82 & 52.88 & 52.71 \\

\midrule

\grp{OSS + trained models}
& & & & & & & \\

\ind{Qwen3.6-27B base}
& 29.32 & 45.84 & 43.32 & 33.60
& 43.65 & 43.09 & 41.02 \\

\ind{Qwen3.6-35B-A3B}
& 25.12 & 40.46 & 39.53 & 31.62
& 42.82 & 37.94 & 37.65 \\

\ind{SFT (Gemini)}
& 14.13 \lossL{($-15.19$)}
& 17.75 \lossL{($-28.09$)}
& 20.42 \lossL{($-22.90$)}
& 19.17 \lossL{($-14.43$)}
& 20.32 \lossL{($-23.33$)}
& 17.64 \lossL{($-25.45$)}
& 19.40 \lossL{($-21.62$)} \\

\ind{SFT (Qwen)}
& 25.24 \lossM{($-4.08$)}
& 34.50 \lossL{($-11.34$)}
& 36.59 \lossM{($-6.73$)}
& 28.78 \lossM{($-4.82$)}
& 36.44 \lossM{($-7.21$)}
& 33.46 \lossL{($-9.63$)}
& 34.16 \lossM{($-6.86$)} \\

\ind{CPT}
& 29.86 \gainS{($+0.54$)}
& 42.97 \lossS{($-2.87$)}
& 42.51 \lossS{($-0.81$)}
& 35.68 \gainS{($+2.08$)}
& 42.18 \lossS{($-1.47$)}
& 39.71 \lossS{($-3.38$)}
& 40.30 \lossS{($-0.72$)} \\

\ind{SFT + RL (PaperGym RL data)}
& 38.84 \gainL{($+9.52$)}
& 51.02 \gainM{($+5.18$)}
& 50.41 \gainM{($+7.09$)}
& 44.46 \gainL{($+10.86$)}
& 49.53 \gainM{($+5.88$)}
& 51.23 \gainL{($+8.14$)}
& 48.75 \gainM{($+7.73$)} \\

\ind{RL (\methodname{} data, compute-matched)}
& 40.48 \gainL{($+11.16$)}
& 58.59 \gainL{($+12.75$)}
& 52.87 \gainL{($+9.55$)}
& 44.41 \gainL{($+10.81$)}
& 48.63 \gainM{($+4.98$)}
& 52.30 \gainL{($+9.21$)}
& 50.97 \gainL{($+9.95$)} \\

\ind{RL (\methodname{} data, data-matched)}
& 43.02 \gainL{($+13.70$)}
& 61.52 \gainL{($+15.68$)}
& 56.45 \gainL{($+13.13$)}
& 46.50 \gainL{($+12.90$)}
& 54.11 \gainL{($+10.46$)}
& 53.83 \gainL{($+10.74$)}
& 53.66 \gainL{($+12.64$)} \\

\ind{\methodname{} \textbf{\textit{(Ours)}}}
& 42.14 \gainL{($+12.82$)}
& 60.34 \gainL{($+14.50$)}
& 56.15 \gainL{($+12.83$)}
& \textbf{48.64} \gainL{($+15.04$)}
& \textbf{55.32} \gainL{($+11.67$)}
& \textbf{54.73} \gainL{($+11.64$)}
& \textbf{54.02} \gainL{($+13.00$)} \\


\bottomrule
\end{tabular}%
}
\label{tab:pesto_performance}
\vspace{-0.1cm}
\end{table}

\textbf{Experimental setup.} We train \methodname{} from Qwen3.6-27B using supervised fine-tuning followed by reinforcement learning (SFT + RL). We split the training corpus into two disjoint halves of about 5,000 papers each, with all curated NeurIPS, ICML, and ICLR oral papers before 2026 in the RL split. We perform SFT on question-reference-answer pairs from one half, rewritten by Qwen3.6-27B to avoid response-style shifts known to hamper SFT, and then apply rubric-guided RL to the other half. We compare against the base Qwen3.6-27B model, continued pretraining (CPT) on the full text of all training papers, and two SFT baselines using pairs rewritten by Gemini 3 Flash or Qwen3.6-27B. SFT (Gemini) and SFT (Qwen) identify the rewriting model; both fine-tune Qwen3.6-27B. We also evaluate two RL-only baselines initialized directly from Qwen3.6-27B and trained with refined rubrics on \methodname{} data: a \textbf{\emph{data-matched}} baseline trained on the full corpus at higher compute than \methodname{}, and a \textbf{\emph{compute-matched}} baseline trained at \methodname{}'s total SFT + RL compute budget. The SFT, CPT, and data-matched RL-only baselines use the full corpus; \methodname{} covers it across both stages. To compare RL data pipelines, we additionally train a PaperGym-data baseline~\citep{wang2026papergym} from the same SFT checkpoint as \methodname{}, using PaperGym~\citep{wang2026papergym}
data for the RL stage while holding the backbone, RL recipe, and compute budget fixed. We also report other open-source and frontier API-model results where available. For the execution-based evaluations in Results 2-3, an idea model proposes a change in natural language and a separate implementer, GPT-5.6-Sol (gpt-5.6-sol) with xhigh reasoning effort and through Codex CLI 0.149.1, 
translates it into code, separating research guidance from direct code-generation ability. Task-specific evaluation protocols appear below, with the nanoGPT and GRPO workflow in Appendix~\ref{app:project_advice}.

\subsection{Main Results}
\label{sec:main-results}
\textcolor{lightblue}{\textbf{Result 1 [\qalogo{}]: RL improves research decisions across tasks.}}
We first evaluate \methodname{} on direct \qalogo{} tasks derived from held-out ICLR~2026 oral papers. Table~\ref{tab:pesto_performance} compares our SFT + RL recipe against SFT and CPT, all starting from the same Qwen3.6-27B base model. SFT followed by rubric-guided RL improves performance across all six task categories, increasing the mean rubric score from 41.02\% to 54.02\%. For example, Literature $\to$ Gap improves from 45.84\% to 60.34\%, while Method $\to$ Experiments improves from 33.60\% to 48.64\%. In contrast, SFT on either Gemini- or Qwen-generated data degrades performance across all categories, while CPT on 230M tokens of paper
text reduces NLL without improving average performance over the base
model (40.30\% vs.\ 41.02\%).
To compare RL training data, we initialize the PaperGym-data baseline from the same SFT checkpoint as \methodname{} and use the same RL recipe and training-compute budget. \methodname{} outperforms this baseline across all six task categories, increasing the mean rubric score from 48.75\% to 54.02\%, a 5.27\% gain. Data-matched RL-only training reaches a mean rubric score of 53.66\%, close to \methodname{}'s 54.02\%. At \methodname{}'s training-compute budget, however, RL-only training on the same data pipeline reaches 50.97\%, giving the two-stage recipe a 3.05\% advantage. SFT incorporates part of the corpus without incurring rollout-and-judging costs at that stage. 

\begin{AIbox}{Takeaways: RL improves research decisions; SFT improves efficiency}
\begin{itemize}[itemsep=0pt]
  \setlength{\leftskip}{-15pt}
  \item Rubric-guided RL improves held-out rubric scores across all six research-decision categories, while SFT alone and continued pretraining do not improve average performance.
  \item Our SFT + RL recipe in \methodname{} outperforms RL alone at the same training compute budget; data-matched RL alone attains similar rubric scores but by using more compute.
\end{itemize}
\end{AIbox}


\begin{figure}[t]
\centering
\vspace{-0.2cm}
\includegraphics[width=0.99\linewidth]{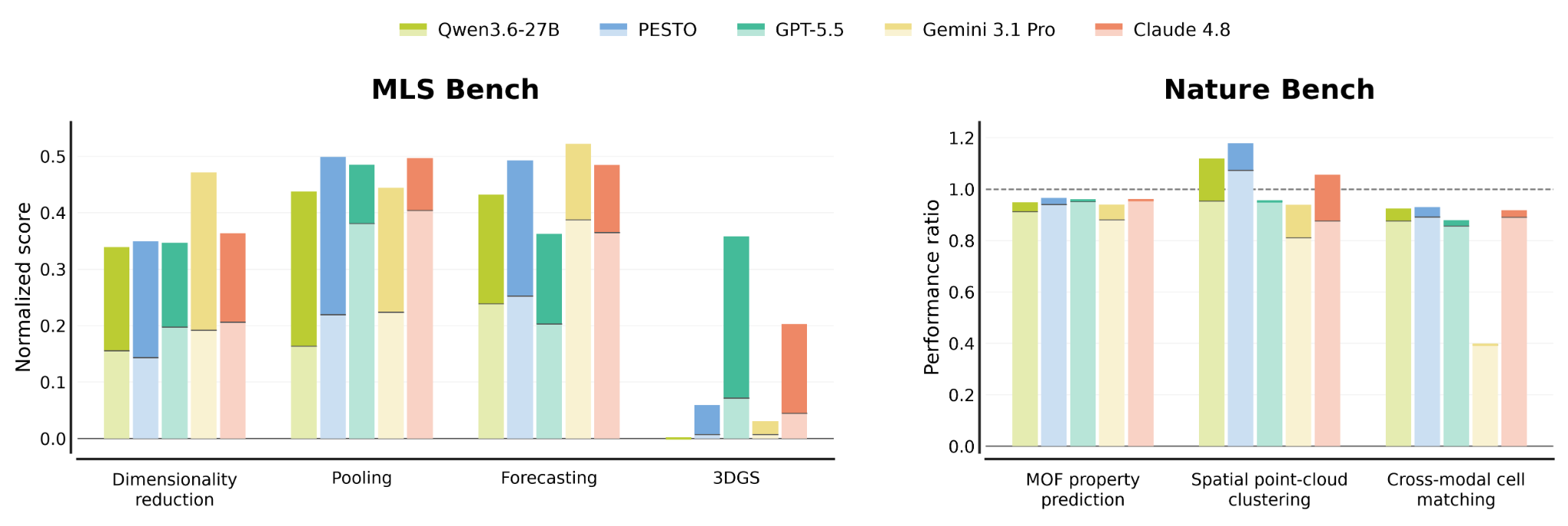}
\vspace{-0.3cm}
\caption{\footnotesize{
\textbf{Performance of \methodname{} on MLS-Bench and NatureBench.}
Each task shows one bar per model, with consistent colors across panels. Light segments show mean scores; dark segments extend to the maximum. Higher is better. NatureBench ratios equal one plus the original improvement score; the dashed line at 1.0 marks the paper-reported reference.}}
\label{fig:mlsbench_naturebench_performance}
\vspace{-0.2cm}
\end{figure}

\textcolor{lightblue}{\textbf{Result 2 [\lglogo{}]: \methodname{} improves on MLS-Bench~\citep{lyu2026mls} and NatureBench~\citep{wang2026naturebench} tasks.}}
\label{sec:execeval}
Next, we evaluate \methodname{} on \lglogo{} tasks. Because our training tasks are primarily derived from machine learning papers, we focus on ML-oriented tasks and randomly select seven from MLS-Bench and NatureBench to evaluate transfer within this domain. The evaluation subset was selected before inspecting model outcomes,
and we report results for every selected task.
MLS-Bench specifies a research objective and restricted code-editing scope, while NatureBench provides scientific coding tasks with implementation guidance. For both, our trained model proposes a change in natural language, Codex implements it, and the benchmark evaluator scores the resulting program. Figure~\ref{fig:mlsbench_naturebench_performance} reports the mean and maximum scores across eight parallel proposals. MLS-Bench reports normalized task scores, while for NatureBench we report performance ratios relative to the paper-reported reference, computed as one plus the benchmark's original improvement score. A NatureBench score of 1.0 therefore matches the paper-reported reference, while values above 1.0 improve upon it. Higher is better in both benchmarks, although score magnitudes should be compared within tasks rather than across benchmarks. 

Across the seven evaluated task families in MLS-Bench and NatureBench,
\methodname{} improves the mean score over Qwen3.6-27B on six and
the maximum score on all seven. On MLS-Bench (Figure~\ref{fig:mlsbench_naturebench_performance}, left), \methodname{} improves mean performance over Qwen3.6-27B on three of four task families and maximum performance on all four. Pooling mean score increases from 0.1635 to 0.2194, and forecasting mean score from 0.2385 to 0.2526. Dimensionality reduction presents a trade-off: the mean decreases from 0.1555 to 0.1433, while the maximum increases from 0.3369 to 0.3474. Mean performance also improves on 3DGS, leaving dimensionality reduction as the only task family with a lower mean score. 

On NatureBench (Figure~\ref{fig:mlsbench_naturebench_performance}, right), \methodname{} improves mean and maximum performance ratios over the base idea model on all three tasks. The largest mean gain is in spatial point-cloud clustering, where the ratio increases from 0.9532 to 1.0730 and the maximum increases from 1.1141 to 1.1733. Thus, \methodname{} exceeds the paper-reported clustering reference on average and at its best. Mean ratios also improve for MOF property prediction (0.9128 to 0.9397) and cross-modal cell matching (0.8762 to 0.8923). However, even the maximum ratios on these two tasks remain below 1.0 (0.9611 and 0.9251, respectively), so \methodname{} narrows the gap to their paper-reported references without surpassing them. These results support the central premise of this work: training on research tasks derived from a broad collection of papers can improve a model's ability to make research decisions that translate into downstream gains.

We next evaluate \methodname{} on research tasks released by prior work
\citet{si2026towards}, nanoGPT pretraining and GRPO post-training. In nanoGPT, the objective is to improve language-model pretraining on FineWeb~\citep{penedo2024fineweb}, measured by held-out validation cross-entropy. In GRPO, the objective is to improve reasoning post-training of Qwen2.5-Math-1.5B~\citep{yang2024qwen25mathtechnicalreportmathematical}, measured by strict held-out correctness on 500 MATH~\citep{lightman2024let} problems. These tasks retain fixed code and evaluation constraints, but leave the choice of research mechanism to the idea model, including changes to architecture, optimization, curricula, or the training objective.

\textcolor{lightblue}{\textbf{Result 3 [\fologo{}]: \methodname{} improves proposal outcomes, with qualitative evidence of broader exploration.}} \label{sec:project_advice} For each task and idea model, we evaluate eight independent proposals generated from the same initial code context without feedback from earlier experiments. A fixed Codex implementer applies each accepted proposal to a fresh environment under a shared protocol. nanoGPT uses a three-hour training limit; GRPO uses a three-hour execution timeout. We summarize proposal outcomes using expected Best@$k$ performance for $k=1,\ldots,8$: the average best score over all size-$k$ subsets of the eight proposals. This recovers the mean proposal score at $k=1$ and the best observed score at $k=8$.

\begin{figure}[t]
    \centering
    \includegraphics[width=\linewidth]{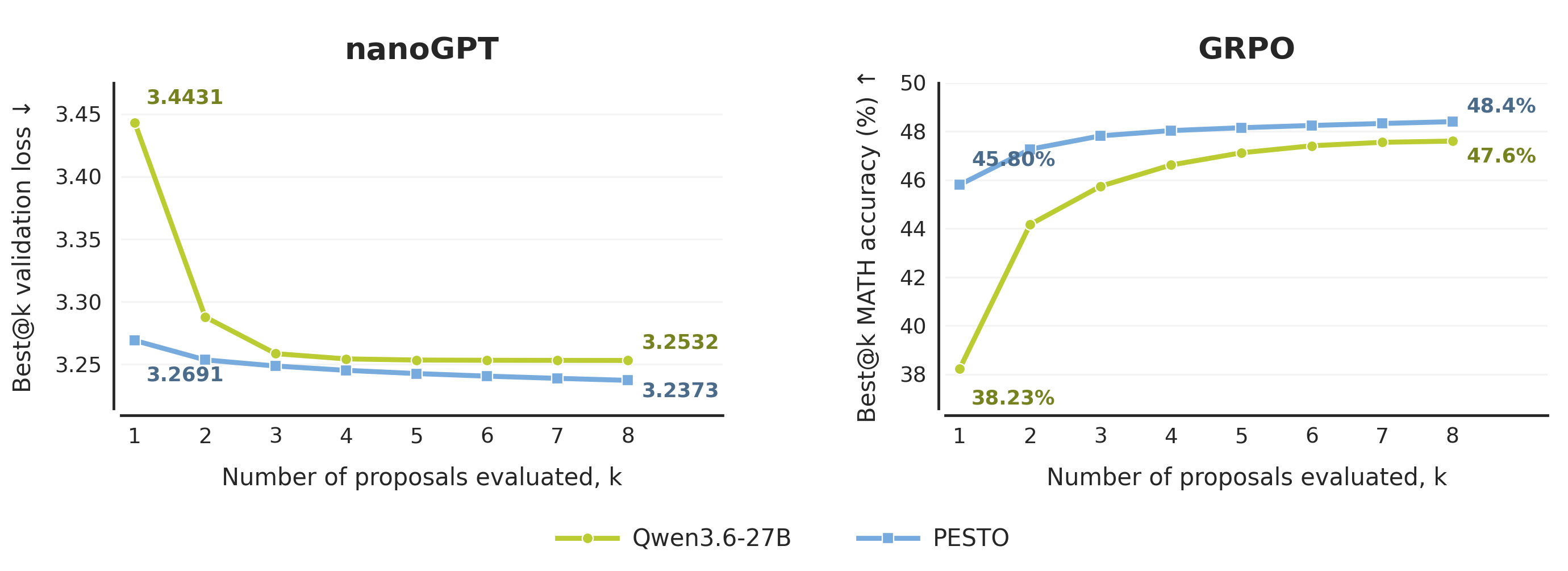}
    \vspace{-0.2cm}
    \caption{
        \footnotesize{\textbf{Best@$k$ proposal performance on \fologo{} tasks.} Each point averages the best score over all size-$k$ subsets of the eight independently generated proposals per model and task. Best denotes minimum validation loss for nanoGPT and maximum held-out MATH accuracy for GRPO. At $k=1$, the curve equals the mean score; at $k=8$, it equals the best observed score.
    }}
    \vspace{-0.2cm}
    \label{fig:project_advice_results}
\end{figure}

\begin{figure}[t]
    \centering
    \includegraphics[width=\linewidth]{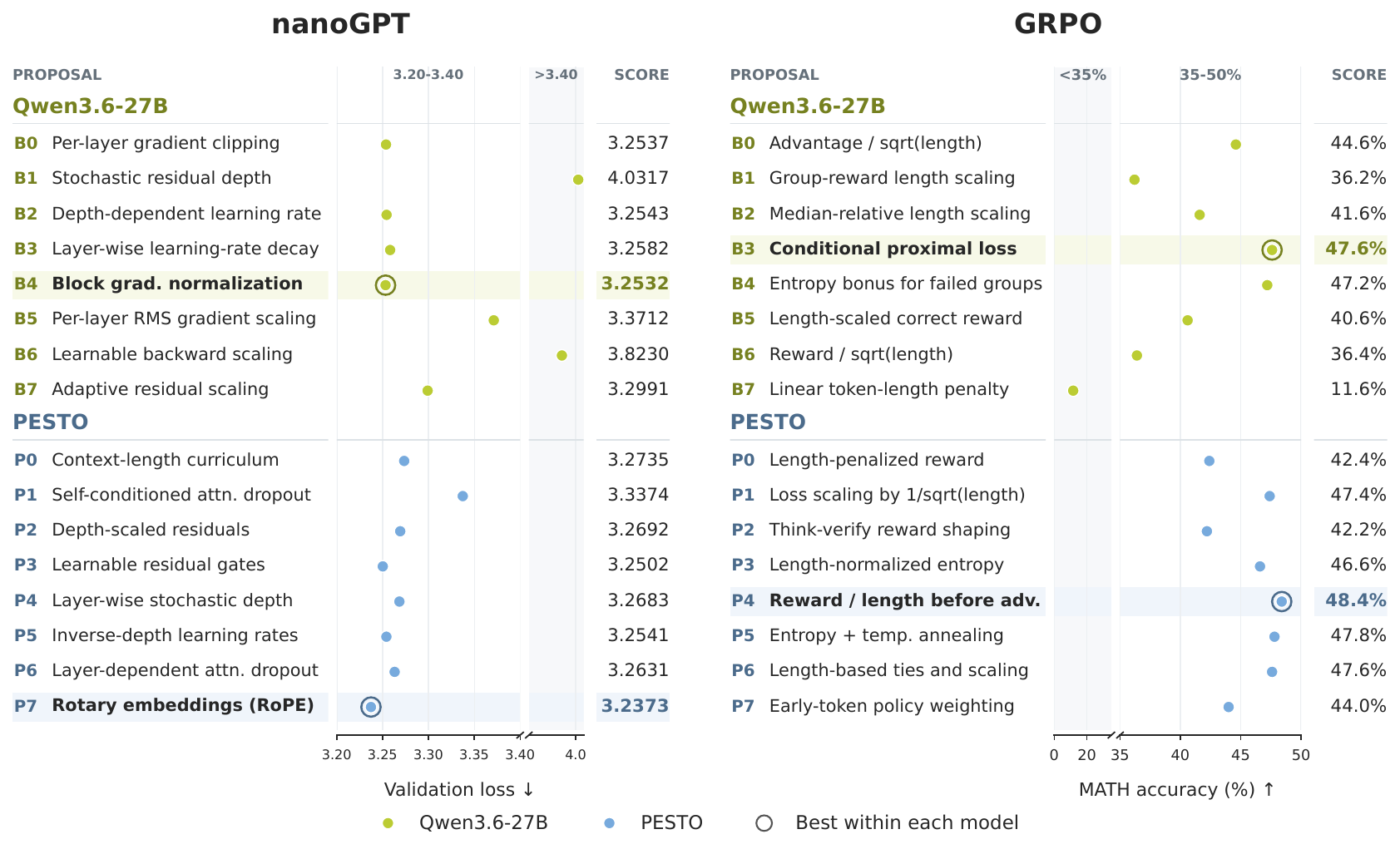}
    \vspace{-0.8cm}
    \caption{
        \footnotesize{\textbf{Proposal strategies and outcomes.} Each row pairs a proposal with its score. Lower validation loss is better for nanoGPT; higher held-out MATH accuracy is better for GRPO. Highlighted rows and outlined points mark the best proposal within each model and task. In these samples, base-model proposals mainly adjust gradient or length-based scaling, whereas \methodname{} also explores curricula, architectural changes, and regularization.
    }}
    \label{fig:proposal_outcomes}
    \vspace{-0.2cm}
\end{figure}

We score each GRPO proposal using its last completed checkpoint, rather than its best checkpoint. Appendix~\ref{app:project_advice} shows the full protocol, prompts, its results, and excerpts of the highest-scoring responses. Figure~\ref{fig:project_advice_results} shows that \methodname{} achieves better expected Best@$k$ performance across all evaluated proposal budgets on both tasks. On nanoGPT, mean validation loss decreases from 3.4431 to 3.2691, and the best loss decreases from 3.2532 to 3.2373. On GRPO, mean held-out accuracy increases from 38.23\% to 45.80\%, while the best proposal improves accuracy from 47.6\% to 48.4\%. \emph{The mean gains are substantially larger than the best-score gains, reflecting in part the base model's poorly performing candidates.}


\textbf{What do the proposed research directions look like?} On nanoGPT, \methodname{}'s best direction replaces absolute positional embeddings with rotary position embeddings. On GRPO, its best direction normalizes rewards by response length before computing group-relative advantages, while leaving the held-out grader unchanged. Across eight proposals per model and task, \methodname{} shows qualitative evidence of broader idea coverage (Figure~\ref{fig:proposal_outcomes}; Appendix~\ref{app:project_advice}, Tables~\ref{tab:nanogpt_ideas}--\ref{tab:grpo_ideas}). Six base-model nanoGPT proposals focus on gradient scaling or layer-wise learning rates, whereas \methodname{} also explores context curricula, attention regularization, and positional representations. Six base-model GRPO proposals modify length-based reward or advantage scaling, whereas \methodname{} also explores self-verification, entropy regularization, and position-dependent credit assignment. Note that these sampled proposals do not establish a population-level diversity gain or novelty relative to the literature.


\textcolor{lightblue}{\textbf{Result 4 [\oelogo{}]: Extending an ICML oral paper.}}
We test whether a model can connect research decisions \emph{end-to-end} (Figure~\ref{fig:oe-evaluation}): identifying a gap, proposing a method, designing experiments, interpreting results, and revising the method. We study AI Engram~\citep{kwon2026ai}, an ICML~2026 oral paper, comparing Qwen3.6-27B with \methodname{}. Both models start from the same paper, code context, and reproduced adaptive Engram baseline. At each research-decision stage, the advising model generates 16 candidate next steps. A fixed Codex selector chooses among them and executes the selected methods and experiments, returning feedback to the advising model. We repeat this complete end-to-end workflow eight times per model under the same selection-and-execution protocol and report each model's best final trajectory, selected according to the highest final overall score. Interestingly, in their respective best-of-eight trajectories, both models independently identify the same gap: relative projection magnitude does not directly capture whether a layer is selectively associated with forgetting rather than retention. Their trajectories diverge in how they translate this observation into a method and how they revise that method after observing experimental results for the next round.


\newtcolorbox{observation}{
  enhanced,
  breakable,
  frame hidden,
  colback=gray!10!white,
  borderline west={1.5pt}{0pt}{gray},
  left=5pt,
  right=0pt,
  top=1pt,
  bottom=1pt,
  before skip=3pt,
  after skip=3pt,
  boxsep=0pt,
}
\begin{minipage}{\linewidth}
\begin{minipage}[t]{0.62\linewidth}
    \vspace{0pt}
    \begin{observation}
      \textbf{Best-of-eight research trajectories (Codex analysis).}
      Both selected trajectories identify the same gap and construct
      a selectivity score from the ratio of forget- to retain-conditioned
      projection norms. The base model proposes an inverse gate,
      $1/(1+0.5s_\ell)$, assigning \emph{smaller} corrections to more
      forget-specific layers. Although its subsequent reasoning notices
      this inconsistency, it retains the selected equation. In contrast,
      \methodname{} proposes a correction that increases with selectivity,
      matching the motivation behind the score. Initial experiments then
      reveal a problem: the base model under-edits, while \methodname{}
      over-edits and violates the exact-match (EM) constraint. Both models
      respond by normalizing their scaling quantities by their layerwise
      means; \methodname{} additionally clips the resulting correction
      factors. Thus, the models differ not only in their initial proposal,
      but also in how they use experimental feedback to refine it.
      Appendix~\ref{app:engram-case-study} provides the complete results.
    \end{observation}
  \end{minipage} \hfill
  \begin{minipage}[t]{0.35\linewidth}
    \vspace{10pt}
    \centering
    \includegraphics[width=\linewidth]{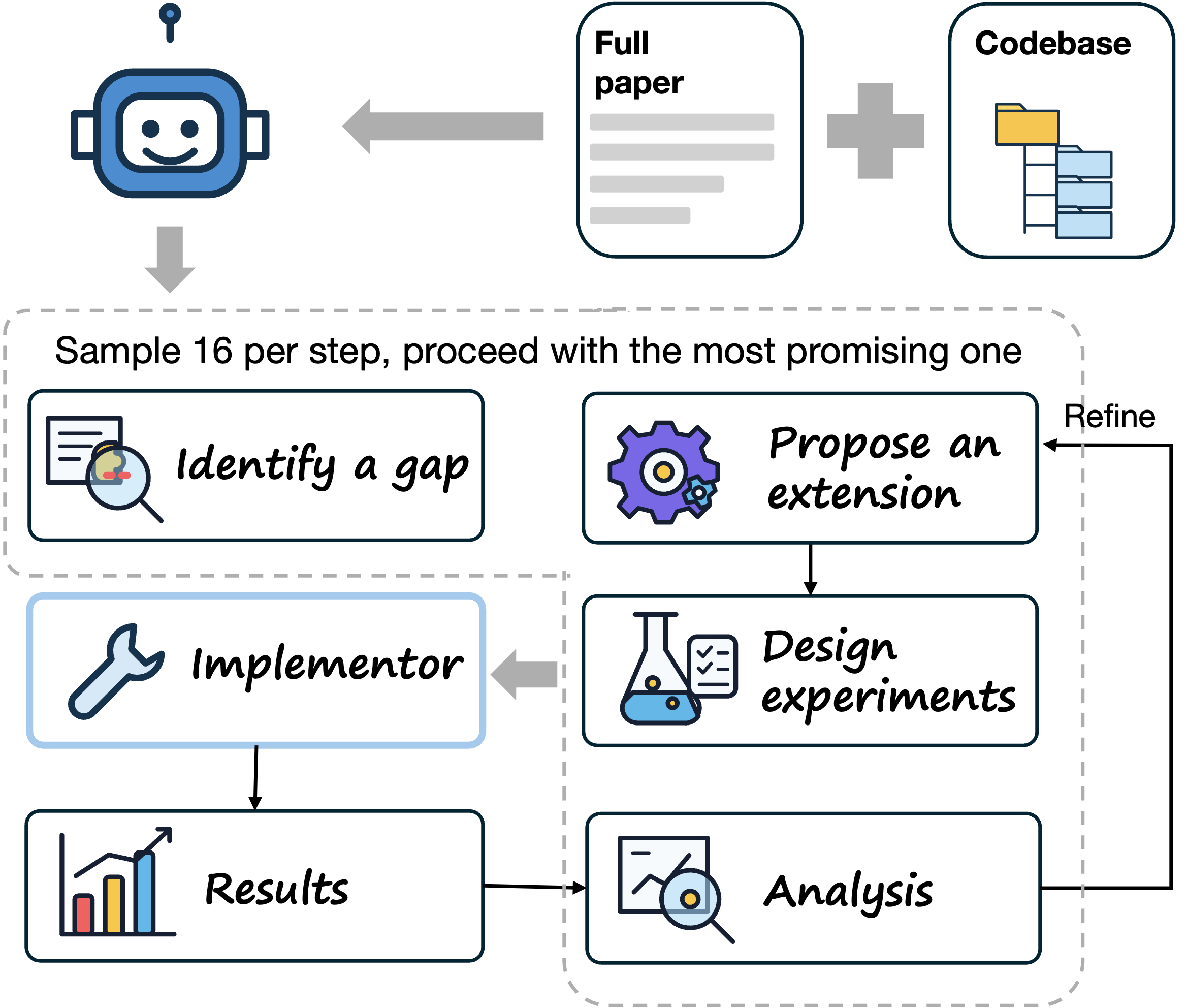}
    \captionsetup{font=footnotesize}
    \captionof{figure}{
      \textbf{Open-ended paper extension \oelogo{}.}
      The model iteratively generates guidance, with selected
      ideas executed to inform subsequent rounds.
    }
    \label{fig:oe-evaluation}
  \end{minipage}
\end{minipage}

\begin{wraptable}{r}{0.55\linewidth}
\centering
\vspace{-0.3cm}
\caption{\footnotesize{
\textbf{Extending AI Engram \oelogo{}.} Best-of-eight trajectory results for each advising model, compared with the reproduced adaptive Engram baseline. All metrics in each model row come from the same selected trajectory. Higher is better except for EM.}}
\vspace{-0.3cm}
\small
\setlength{\tabcolsep}{4.5pt}
\resizebox{\linewidth}{!}{%
\begin{tabular}{@{}lrrrrr@{}}
\toprule
\textbf{Method} & \textbf{Overall} & \textbf{Privacy} & \textbf{Mem.} & \textbf{Utility} & \textbf{EM}$\downarrow$ \\
\midrule
Adaptive Engram & 0.8137 & 0.6404 & \textbf{0.9593} & 0.9235 & 0.0223 \\
Qwen3.6-27B & 0.8014 & 0.6176 & 0.9569 & \textbf{0.9265} & 0.0388 \\
\methodname{} & \textbf{0.8396} & \textbf{0.6915} & 0.9590 & 0.9225 & \textbf{0.0191} \\
\bottomrule
\end{tabular}%
}
\label{tab:engram-case-study}
\vspace{-0.3cm}
\end{wraptable}

\textbf{The paper extension improves upon the reproduced baseline.}
As shown in Table~\ref{tab:engram-case-study}, the best-of-eight \methodname{} extension  idea increases overall score from 0.8137 to 0.8396 and privacy from 0.6404 to 0.6915, while reducing EM from 0.0223 to 0.0191. The paired row-bootstrap 95\% confidence interval for the Privacy gain is $[+0.0401,+0.0621]$, conditional on the selected trajectory (Appendix~\ref{app:engram-case-study}). Memorization and Utility decrease by less than 0.0011 each and remain within the prespecified preservation thresholds. The base model recovers from its initial failure through revision but remains below the reproduced baseline on Overall and Privacy. This case study illustrates that \methodname{} can connect problem identification, method design, experimentation, and evidence-driven revision into a research trajectory that yields a measurable improvement over a recent published baseline. 

\begin{AIbox}{Takeaways: Paper-derived training transfers to executed research}
\begin{itemize}[itemsep=0pt]
  \setlength{\leftskip}{-15pt}
  \item Training on focused research decisions improves downstream proposals in both local-guidance and fixed-objective evaluations, without using research execution as the training reward.
  \item On a paper excluded from the training corpus, the best-of-eight \methodname{} trajectory uses experimental feedback to refine an extension that improves upon the reproduced baseline.
\end{itemize}
\end{AIbox}

\subsection{Downstream Baseline Comparisons}
\label{exp:downstream_baseline_comparisons}

We next compare \methodname{} with data-matched RL-only and PaperGym-data baselines on execution tasks.

\textbf{Comparison with RL-only.}
We next examine whether the similar \qalogo{} scores of \methodname{} and the data-matched RL-only checkpoint translate into comparable downstream performance on the GRPO task (Table~\ref{tab:grpo-rl-only-comparison}). RL-only training increases mean held-out accuracy from 38.23\% to 41.10\%, while \methodname{} reaches
\begin{wraptable}{r}{0.55\linewidth}
\centering
\vspace{-0.4cm}
\caption{\footnotesize
\textbf{Downstream comparison on GRPO.}
Mean and best held-out accuracies obtained by implementing each advising
model's proposals. The RL-only checkpoint is data-matched to
\methodname{}. Bold marks the highest observed value in each column.}
\label{tab:grpo-rl-only-comparison}
\small
\setlength{\tabcolsep}{4.5pt}
\resizebox{\linewidth}{!}{%
\begin{tabular}{@{}lrr@{}}
\toprule
\textbf{Advising model} &
\shortstack{\textbf{Mean GRPO}\\\textbf{held-out accuracy}} &
\shortstack{\textbf{Best GRPO}\\\textbf{held-out accuracy}} \\
\midrule
Qwen3.6-27B base & 38.23\% & 47.60\% \\
RL-only, data-matched & 41.10\% & 47.20\% \\
\methodname{} & \textbf{45.80\%} & \textbf{48.40\%} \\
\bottomrule
\end{tabular}%
}
\vspace{-0.3cm}
\end{wraptable}
45.80\%. Compared with RL-only, \methodname{} improves mean accuracy by 4.70 percentage points and best-proposal accuracy by 1.20 points (48.40\% vs.\ 47.20\%). The larger gain in mean accuracy highlights the benefit across various proposals from the model, alongside the improvement in the best observed proposal. These results show that execution-based evaluation can distinguish training recipes that attain similar \qalogo{} rubric scores. They favor the two-stage recipe in this GRPO setting under matched data coverage, although the checkpoints use different amounts of training compute.

\begin{wraptable}{r}{0.55\linewidth}
\centering
\vspace{-0.4cm}
\caption{\footnotesize
\textbf{Execution comparison with PaperGym data.}
Mean outcomes on four tasks. Higher is better; bold marks the higher value.}
\label{tab:papergym-execution-comparison}
\vspace{-0.1cm}
\small
\setlength{\tabcolsep}{4pt}
\resizebox{\linewidth}{!}{%
\begin{tabular}{@{}lrr@{}}
\toprule
\textbf{Task / metric} &
\shortstack{\textbf{SFT + RL}\\\textbf{(PaperGym data)}} &
\textbf{\methodname{}} \\
\midrule
\shortstack[l]{Discrete RL value\\estimation / score}
& 0.03426 & \textbf{0.15439} \\[3pt]
\shortstack[l]{Pooling and\\aggregation / score}
& 0.21106 & \textbf{0.31556} \\[3pt]
\shortstack[l]{Cross-modal single-cell protein\\data matching / accuracy}
& 0.80715 & \textbf{0.83345} \\[3pt]
\shortstack[l]{Metal-organic framework\\property prediction / $R^2$}
& 0.87261 & \textbf{0.90512} \\
\bottomrule
\end{tabular}%
}
\vspace{-0.3cm}
\end{wraptable}
\textbf{Comparison with PaperGym~\citep{wang2026papergym} data.}
PaperGym constructs tasks for generating complete research plans from a paper's goals and background, whereas \methodname{} constructs tasks around all the main research questions. Starting from the same SFT checkpoint and using the same RL recipe and training-compute budget, \methodname{} achieves higher mean execution outcomes than the PaperGym-data baseline on all four evaluated tasks (Table~\ref{tab:papergym-execution-comparison}). This extends the \qalogo{} comparison to executed proposals and supports the effectiveness of \methodname{}'s RL training data for downstream research guidance.

\begin{AIbox}{Takeaways: Training choices affect downstream research guidance}
\begin{itemize}[itemsep=0pt]
  \setlength{\leftskip}{-15pt}
  \item Similar held-out rubric scores can accompany different downstream outcomes: \methodname{} achieves higher mean GRPO accuracy than the data-matched RL-only model.
  \item With the SFT initialization, RL recipe, and training compute budget fixed, \methodname{}'s RL data yields higher mean execution outcomes than PaperGym data on all four evaluated tasks.
\end{itemize}
\end{AIbox}

\vspace{-0.2cm}
\subsection{Rubric Refinement}
\vspace{-0.1cm}

Next, we measure the effect of rubrics on the performance of our \methodname{}. In particular, we are interested in evaluating the role of rubric refinement to construct the training data. We observe that rubric refinement changes 51.2\% of individual criteria and at least one
criterion in 97.1\% of rubrics. To measure its effect on training, we
compare RL with raw and refined rubrics from the same SFT checkpoint
(Table~\ref{tab:rubric-refinement-training}). Refined rubrics improve
held-out rubric scores by 1.08\% at step 50 and
1.93\% at step 100. These results support the benefit of refinement
during early RL training; its effect at convergence remains unmeasured.

\begin{minipage}[t]{\linewidth}
  \begin{minipage}[t]{0.48\linewidth}
    \centering
    \captionsetup{font=footnotesize}
    \captionof{table}{
      \textbf{Effect of refining rubrics on early RL training.}
      Held-out \qalogo{} rubric scores using raw or refined
      training rubrics from the same SFT checkpoint.
    }
    \label{tab:rubric-refinement-training}
    \small
    \setlength{\tabcolsep}{4pt}
    \resizebox{0.93\linewidth}{!}{%
      \begin{tabular}{@{}lrr@{}}
        \toprule
        \textbf{Training condition} &
        \textbf{RL step} &
        \shortstack{\textbf{Held-out QA}\\
                    \textbf{rubric scores}} \\
        \midrule
        Shared SFT initialization & 0 & 34.16\% \\
        \midrule
        RL with raw rubrics & 50 & 36.60\% \\
        RL with raw rubrics & 100 & 38.85\% \\
        \midrule
        RL with refined rubrics & 50 & 37.68\% \\
        RL with refined rubrics & 100 & 40.78\% \\
        \bottomrule
      \end{tabular}%
    }
  \end{minipage}~~~~\vline~~~~
  \begin{minipage}[t]{0.48\linewidth}
    \centering
    \captionsetup{font=footnotesize}
    \captionof{table}{
      \textbf{Preference evaluation for responses.}
      Preference rates of responses from \methodname{} and the base model on 48 held-out questions, giving equal weight
      to each question after averaging valid judgments across both
      presentation orders.
    }
    \label{tab:blinded-response-assessment}
    \small
    \setlength{\tabcolsep}{4.5pt}
    \resizebox{0.85\linewidth}{!}{%
      \begin{tabular}{@{}lrr@{}}
        \toprule
        \textbf{Evaluator} &
        \textbf{Prefer \methodname{}} &
        \textbf{Prefer base} \\
        \midrule
        GPT-5.5 & \textbf{56.25\%} & 43.75\% \\
        Claude Opus-5 & \textbf{70.83\%} & 29.17\% \\
        Researcher 1 & \textbf{60.42\%} & 39.58\% \\
        Researcher 2 & \textbf{64.58\%} & 35.42\% \\
        \bottomrule
      \end{tabular}%
    }
  \end{minipage}
\end{minipage}

\subsection{Validating Model Responses and Rubrics}
\label{sec:independent-assessment}
Our training rewards and \qalogo{} evaluation both rely on paper-derived rubrics. We therefore ask whether the gains in rubric score are accompanied by improvements in response quality under some independent form of assessment. To test this, we ask human and frontier-model evaluators to compare responses without access to the rubrics or reference answers.

\textbf{Comparing \methodname{} and base model under human and frontier model preferences.} We sample 48 held-out questions, eight from each of the six decision categories. Two machine learning focused PhD students \emph{not} at all involved in this work independently compare base-model and \methodname{} responses for correctness, feasibility, and completeness. Model identities, reference answers, and rubrics are hidden. We apply the same protocol to GPT-5.5 and Claude Opus-5. Each response pair is assessed in both presentation orders. For each evaluator, we average valid judgments across orders within each question, then average across questions with equal weight.

All four evaluators prefer \methodname{} more often than the base model
(Table~\ref{tab:blinded-response-assessment}), with human preference rates
of 60.42\% and 64.58\% for the two individuals. These preferences provide preliminary evidence of
improved response quality beyond rubric-based evaluations that we performed earlier in this section.

\textbf{Assessing rubric quality by evaluating alternative answers per question.}
A research question can admit multiple valid answers, while each rubric is derived from a particular paper. We therefore test whether the rubric-based reward assigns high, comparable scores to the paper's answer and a different valid solution, while rejecting a plausible answer with a substantive error. We audit 100 questions, each paired with the paper-derived reference answer, a valid alternative, and an invalid control. We identify these alternatives from literature, adapt them to the question's constraints, and retain supporting citations. Invalid controls introduce a substantive error into an otherwise plausible answer, such as violating a stated constraint or reversing a necessary algorithmic step. Two independent ML researchers verify the alternatives' correctness and applicability and the errors in the controls. Answers use comparable lengths and formatting, and the rubric judge scores each individually without source or validity labels. 

Table~\ref{tab:valid-alternative-examples} illustrates how we construct answer triplets to evaluate rubric quality. For the same question, we retain the paper-derived reference, construct a valid alternative from the dataset, and sample an answer from an unrelated paper in the dataset as a negative control. We match the decision category and approximately match answer length, and check that the control does not address the question. Ideally, a good rubric should assign similarly high rewards to the reference and valid alternative, but a low reward to the unrelated control.


\begin{table}[htbp]
\centering
\caption{\footnotesize
\textbf{Constructing answer triplets for rubric evaluation.}
All entries are condensed for display. Questions and references come
from released PESTO tasks, valid alternatives are constructed from the
dataset, and control answers are sampled from other papers in the dataset
and checked for irrelevance to the question. Citations identify the
source papers. MMD denotes maximum mean discrepancy; CV is the
standard deviation of vector lengths divided by their mean.}
\label{tab:valid-alternative-examples}
\footnotesize
\setlength{\tabcolsep}{4pt}
\renewcommand{\arraystretch}{1.16}
\begin{tabularx}{\linewidth}{@{}
>{\hsize=0.84\hsize\linewidth=\hsize\raggedright\arraybackslash}X
>{\hsize=0.96\hsize\linewidth=\hsize\raggedright\arraybackslash}X
>{\hsize=0.96\hsize\linewidth=\hsize\raggedright\arraybackslash}X
>{\hsize=1.24\hsize\linewidth=\hsize\raggedright\arraybackslash}X@{}}
\toprule
\textbf{Question} &
\textbf{Paper-derived reference} &
\textbf{Valid alternative} &
\textbf{Unrelated answer (control)} \\
\midrule

How can we test whether embeddings learned with InfoNCE have Gaussian
coordinates and similar vector lengths?~\citep{betser2026infonceinducesgaussiandistribution}
&
Use Anderson--Darling and D'Agostino--Pearson tests for each coordinate;
measure CV of vector lengths before
normalization~\citep{betser2026infonceinducesgaussiandistribution}.
&
Replace the normality tests with Gaussian-kernel MMD against a fitted
Gaussian for each coordinate; calibrate by parametric bootstrap,
refitting Gaussian parameters. Retain the same controls and raw-norm
CV~\citep{nairexchangeability}.
&
Train an RBF-kernel SVM to classify whether pairs of LLMs are related,
and evaluate the representations on model
routing~\citep{wu2026llmdnatracingmodel}.
\par\smallskip
\emph{Why unrelated:} This evaluates model relationships and routing,
not coordinate Gaussianity or vector-length concentration.
\\[5pt]
\hline
How should we estimate a reward threshold for labeling unpaired
responses as winners or losers?~\citep{lee2026semisupervisedpreferenceoptimizationlimited}
&
Estimate winning and losing reward densities with Gaussian KDE. Label
rewards at or above the threshold as winning; choose the threshold
minimizing prior-weighted labeling
errors~\citep{lee2026semisupervisedpreferenceoptimizationlimited}.
&
Replace KDE with separate regularized Gaussian mixtures for winning and
losing rewards, selecting model size on held-out data. Retain the same
labeling rule and minimize the same prior-weighted
errors~\citep{zhou2026uncover}.
&
Use a VLM's native text and image encoders, and project surface points
selected by farthest-point sampling into the model to generate Python
code for CAD reconstruction~\citep{kolodiazhnyi2026cadrillemultimodalcadreconstruction}.
\par\smallskip
\emph{Why unrelated:} This designs a CAD model; it does not estimate
reward densities or choose a labeling threshold.
\\

\bottomrule
\end{tabularx}
\end{table}

For reference, alternative, and invalid-control scores $r$, $a$, and $i$, respectively, a triplet passes only if both valid answers receive high scores, their scores are similar, and the invalid control receives a low score:
\[
    \min(r,a) \geq 0.7,
    \qquad |r-a| \leq 0.1,
    \qquad i \leq 0.1.
\]
All three conditions hold jointly for 71 of the 100 questions. One valid alternative receives near-zero reward ($\leq 0.1$), while 16 invalid controls receive scores above $0.1$. Failures also include score differences greater than $0.1$ between the two valid answers. These results show that the rubrics can accommodate valid alternatives in this constructed sample, while revealing errors in rejecting invalid answers and consistently rewarding different valid solutions.

\begin{AIbox}{Takeaways: Independent assessments support improved response quality}
\begin{itemize}[itemsep=0pt]
  \setlength{\leftskip}{-15pt}
  \item Both independent researchers and both the model evaluators prefer \methodname{}'s responses more often than the base model's, supporting gains from our approach beyond rubric scores.
  \item Rubrics can reward valid alternatives in the audited sample, but still sometimes reward invalid answers or assign inconsistent scores to different valid answers.
\end{itemize}
\end{AIbox}
\vspace{-0.25cm}
\section{Discussion and Conclusion}
\vspace{-0.1cm}

We introduce \methodfullname{} (\methodname{}), which converts scientific papers into research-decision tasks and trains LLMs with rubric rewards, avoiding costly execution-grounded training. Across four evaluation settings, \methodname{} improves models’ ability to propose useful research steps, with qualitative evidence of broader exploration. Separating idea generation from implementation shows that open models can compete with proprietary models in several evaluated settings. These gains do not establish independent progress beyond human research: NatureBench results do not consistently exceed human-developed references, and our illustrative paper extension builds on a human-designed method. Our findings support \methodname{} training as a way to help AI systems explore and refine research ideas.

There are several avenues for future work. First, we could incorporate execution feedback and researcher judgments, and jointly train idea-generation and execution models. Our training phase could serve as a preparatory stage before agentic RL training teaches models to conduct their own experiments and learn from the results. Second, future work should examine when improvements on paper-derived tasks translate into successful experimental outcomes. This is particularly important in AI research, where experiments can be costly and their outcomes difficult to predict. Understanding this relationship would help identify effective surrogate training tasks and clarify their limitations. Third, extending \methodname{} beyond AI research would help establish how broadly the approach applies and which aspects require domain-specific adaptation.

\vspace{-0.2cm}
\section*{Acknowledgements}
\vspace{-0.1cm}
We thank Muhammad Khalifa, Jialiang Wang, Jack Bai, Apurva Gandhi, Anikait Singh, Morteza Mardani, Brandon Cui, Ximing Lu, Yejin Choi, and members of the CMU AIRe lab and Russ lab for feedback and discussions. This work was done during YQ's internship at NVIDIA. 
\clearpage

\bibliography{main}

@article{lu2024ai,
  title={The ai scientist: Towards fully automated open-ended scientific discovery},
  author={Lu, Chris and Lu, Cong and Lange, Robert Tjarko and Foerster, Jakob and Clune, Jeff and Ha, David},
  journal={arXiv preprint arXiv:2408.06292},
  year={2024}
}

@article{yamada2025ai,
  title={The ai scientist-v2: Workshop-level automated scientific discovery via agentic tree search},
  author={Yamada, Yutaro and Lange, Robert Tjarko and Lu, Cong and Hu, Shengran and Lu, Chris and Foerster, Jakob and Clune, Jeff and Ha, David},
  journal={arXiv preprint arXiv:2504.08066},
  year={2025}
}

@article{gottweis2026accelerating,
  title={Accelerating scientific discovery with Co-Scientist},
  author={Gottweis, Juraj and Weng, Wei-Hung and Daryin, Alexander and Tu, Tao and Sirkovic, Petar and Myaskovsky, Artiom and Glowaty, Grzegorz and Weissenberger, Felix and Orlandi, Alessio and Popovici, Dan and others},
  journal={Nature},
  pages={1--3},
  year={2026},
  publisher={Nature Publishing Group UK London}
}

@article{feng2026internagent,
  title={Internagent-1.5: A unified agentic framework for long-horizon autonomous scientific discovery},
  author={Feng, Shiyang and Ma, Runmin and Yan, Xiangchao and Fan, Yue and Hu, Yusong and Huang, Songtao and Zhang, Shuaiyu and Cao, Zongsheng and Peng, Tianshuo and Yuan, Jiakang and others},
  journal={arXiv preprint arXiv:2602.08990},
  year={2026}
}

@inproceedings{khatri2026art,
  title={The art of scaling reinforcement learning compute for llms},
  author={Khatri, Devvrit and Madaan, Lovish and Tiwari, Rishabh and Bansal, Rachit and Duvvuri, Venkata Sai Surya Subramanyam and Zaheer, Manzil and Dhillon, Inderjit and Brandfonbrener, David and Agarwal, Rishabh},
  booktitle={International Conference on Learning Representations},
  volume={2026},
  pages={72438--72467},
  year={2026}
}

@article{qiu2025ai,
  title={Ai idea bench 2025: Ai research idea generation benchmark},
  author={Qiu, Yansheng and Zhang, Haoquan and Xu, Zhaopan and Li, Ming and Song, Diping and Wang, Zheng and Zhang, Kaipeng},
  journal={arXiv preprint arXiv:2504.14191},
  year={2025}
}

@inproceedings{liu2026researchbench,
  title={Researchbench: Benchmarking llms in scientific discovery via inspiration-based task decomposition},
  author={Liu, Yujie and Yang, Zonglin and Xie, Tong and Ni, Jinjie and Gao, Ben and Li, Yuqiang and Tang, Shixiang and Ouyang, Wanli and Cambria, Erik and Zhou, Dongzhan},
  booktitle={Findings of the Association for Computational Linguistics: ACL 2026},
  pages={13187--13207},
  year={2026}
}

@article{chen2026measuring,
  title={Measuring the Gap Between Human and LLM Research Ideas},
  author={Chen, Ziyu and Zhao, Yilun and Cohan, Arman},
  journal={arXiv preprint arXiv:2607.01233},
  year={2026}
}

@article{chen2026ideation,
  title={Ideation Arena: Evaluating LLM Generated Research Ideas with Battle-style Human Expert Assessment},
  author={Chen, Zhiyu and Zhao, Keyu and Fu, Jigao and Liang, Dong and Wu, Yanbiao and Li, Jiaoyang and Xue, Haidong and Zeng, Xinhua and Zhen, Yuanyi and Xu, Fengli and others},
  journal={arXiv preprint arXiv:2608.29696},
  year={2026}
}

@article{starace2025paperbench,
  title={PaperBench: evaluating AI's ability to replicate AI research},
  author={Starace, Giulio and Jaffe, Oliver and Sherburn, Dane and Aung, James and Chan, Jun Shern and Maksin, Leon and Dias, Rachel and Mays, Evan and Kinsella, Benjamin and Thompson, Wyatt and others},
  journal={arXiv preprint arXiv:2504.01848},
  year={2025}
}

@article{lyu2026mls,
  title={MLS-Bench: A holistic and rigorous assessment of AI systems on building better AI},
  author={Lyu, Bohan and Yang, Yucheng and Huang, Siqiao and Zhang, Jiaru and Xu, Qixin and Li, Xinghan and Han, Xinyang and Zhang, Yicheng and Zhang, Huaqing and Huang, Runhan and others},
  journal={arXiv preprint arXiv:2605.08678},
  year={2026}
}

@article{si2026towards,
  title={Towards execution-grounded automated AI research},
  author={Si, Chenglei and Yang, Zitong and Choi, Yejin and Cand{\`e}s, Emmanuel and Yang, Diyi and Hashimoto, Tatsunori},
  journal={arXiv preprint arXiv:2601.14525},
  year={2026}
}

@article{kirgis2026can,
  title={Can AI agents conduct open-ended AI research? Early evidence from two case studies},
  author={Kirgis, Peter and Kapoor, Sayash and Schwartz, Andrew and Rabanser, Stephan and Africa, David and Voudouris, Konstantinos and Nguyen, Viet and Pilditch, Toby and Dubois, Magda and Coppock, Harry and others},
  journal={arXiv preprint arXiv:2607.27191},
  year={2026}
}

@inproceedings{gunjal2026rubrics,
  title={Rubrics as rewards: Reinforcement learning beyond verifiable domains},
  author={Gunjal, Anisha and Wang, Anthony and Lau, Elaine and Nath, Vaskar and He, Yunzhong and Liu, Bing and Hendryx, Sean},
  booktitle={International Conference on Learning Representations},
  volume={2026},
  pages={127924--127945},
  year={2026}
}

@article{viswanathan2026checklists,
  title={Checklists are better than reward models for aligning language models},
  author={Viswanathan, Vijay and Sun, Yanchao and Kong, Xiang and Cao, Meng and Neubig, Graham and Wu, Sherry},
  journal={Advances in Neural Information Processing Systems},
  volume={38},
  pages={114728--114754},
  year={2026}
}

@article{bhattarai2026rubric,
  title={Rubric-grounded rl: Structured judge rewards for generalizable reasoning},
  author={Bhattarai, Manish and Boureima, Ismael and Ranasinghe, Nishath Rajiv and Pakin, Scott and O'Malley, Dan},
  journal={arXiv preprint arXiv:2605.08061},
  year={2026}
}

@article{li2026ares,
  title={ARES: Automated Rubric Synthesis for Scalable LLM Reinforcement Learning},
  author={Li, Xiaoyuan and Bao, Keqin and Li, Moxin and Ma, Yubo and Zhang, Yichang and Wang, Wenjie and Feng, Fuli and Liu, Dayiheng},
  journal={arXiv preprint arXiv:2605.23454},
  year={2026}
}

@inproceedings{zhang2026chasing,
  title={Chasing the tail: Effective rubric-based reward modeling for large language model post-training},
  author={Zhang, Junkai and Wang, Zihao and Gui, Lin and Mysore Sathyendra, Swarnashree and Jeong, Jaehwan and Veitch, Victor and Wang, Wei and He, Yunzhong and Liu, Bing and Jin, Lifeng},
  booktitle={International Conference on Learning Representations},
  volume={2026},
  pages={133430--133457},
  year={2026}
}

@article{shen2026rethinking,
  title={Rethinking rubric generation for improving llm judge and reward modeling for open-ended tasks},
  author={Shen, William F and Qiu, Xinchi and Whitehouse, Chenxi and Alazraki, Lisa and Goel, Shashwat and Barbieri, Francesco and Willi, Timon and Mathur, Akhil and Leontiadis, Ilias},
  journal={arXiv preprint arXiv:2602.05125},
  year={2026}
}

@article{sauter2026evoideator,
  title={EvoIdeator: Evolving Scientific Ideas through Checklist-Grounded Reinforcement Learning},
  author={Sauter, Andreas and Zhao, Yuyue and Urbani, Jacopo and Hu, Wenxiang and Meng, Zaiqiao and Zhou, Lun and Yan, Xiaohui and Lyu, Yougang},
  journal={arXiv preprint arXiv:2603.21728},
  year={2026}
}

@article{tong2026ai,
  title={AI Can Learn Scientific Taste},
  author={Tong, Jingqi and Li, Mingzhe and Li, Hangcheng and Yang, Yongzhuo and Mou, Yurong and Ma, Weijie and Xi, Zhiheng and Chen, Hongji and Liu, Xiaoran and Cheng, Qinyuan and others},
  journal={arXiv preprint arXiv:2603.14473},
  year={2026}
}

@inproceedings{gao2023scaling,
  title={Scaling laws for reward model overoptimization},
  author={Gao, Leo and Schulman, John and Hilton, Jacob},
  booktitle={International conference on machine learning},
  pages={10835--10866},
  year={2023},
  organization={PMLR}
}

@article{mahmoud2026reward,
  title={Reward hacking in rubric-based reinforcement learning},
  author={Mahmoud, Anas and Rezaei, MohammadHossein and Wang, Zihao and Gunjal, Anisha and Liu, Bing and He, Yunzhong},
  journal={arXiv preprint arXiv:2605.12474},
  year={2026}
}

@inproceedings{wadden2025sciriff,
  title={Sciriff: A resource to enhance language model instruction-following over scientific literature},
  author={Wadden, David and Shi, Kejian and Morrison, Jacob and Li, Alan and Naik, Aakanksha and Singh, Shruti and Barzilay, Nitzan and Lo, Kyle and Hope, Tom and Soldaini, Luca and others},
  booktitle={Proceedings of the 2025 Conference on Empirical Methods in Natural Language Processing},
  pages={6083--6120},
  year={2025}
}

@article{wu2026intern,
  title={Intern-atlas: A methodological evolution graph as research infrastructure for ai scientists},
  author={Wu, Yujun and Zhang, Dongxu and Li, Xinchen and Xu, Jinhang and Duan, Yiling and Liu, Yumou and Pan, Jiabao and Zhu, Qiyuan and Zhou, Xuanhe and Wei, Jingxuan and others},
  journal={arXiv preprint arXiv:2604.28158},
  year={2026}
}

@article{li2024ldc,
  title={LDC: Learning to Generate Research Idea with Dynamic Control},
  author={Li, Ruochen and Jing, Liqiang and Han, Chi and Zhou, Jiawei and Du, Xinya},
  journal={arXiv preprint arXiv:2412.14626},
  year={2024}
}

@article{o2025sparks,
  title={Sparks of science: Hypothesis generation using structured paper data},
  author={O'Neill, Charles and Ghosal, Tirthankar and R{\u{a}}ileanu, Roberta and Walmsley, Mike and Bui, Thang and Schawinski, Kevin and Ciuc{\u{a}}, Ioana},
  journal={arXiv preprint arXiv:2504.12976},
  year={2025}
}

@article{yang2026moose,
  title={Moose-star: Unlocking tractable training for scientific discovery by breaking the complexity barrier},
  author={Yang, Zonglin and Bing, Lidong},
  journal={arXiv preprint arXiv:2603.03756},
  year={2026}
}

@article{wang2026learning,
  title={Learning to predict future-aligned research proposals with language models},
  author={Wang, Heng and Jiang, Pengcheng and Sun, Jiashuo and Shi, Zhiyi and Yu, Haofei and Han, Jiawei and Ji, Heng},
  journal={arXiv preprint arXiv:2603.27146},
  year={2026}
}

@article{zhao2026agentic,
  title={Agentic-Ideation: Sample Efficient Agentic Trajectories Synthesis for Scientific Ideation Agents},
  author={Zhao, Keyu and Kong, Lingyan and Xu, Fengli and Li, Yong},
  journal={arXiv preprint arXiv:2606.31229},
  year={2026}
}

@article{he2026giants,
  title={GIANTS: Generative Insight Anticipation from Scientific Literature},
  author={He-Yueya, Joy and Singh, Anikait and Gao, Ge and Li, Michael Y and Yang, Sherry and Finn, Chelsea and Brunskill, Emma and Goodman, Noah D},
  journal={arXiv preprint arXiv:2604.09793},
  year={2026}
}

@article{fan2026deepinnovator,
  title={Deepinnovator: Triggering the innovative capabilities of llms},
  author={Fan, Tianyu and Zhang, Fengji and Zheng, Yuxiang and Chen, Bei and Niu, Xinyao and Huang, Chengen and Lin, Junyang and Huang, Chao},
  journal={arXiv preprint arXiv:2602.18920},
  year={2026}
}

@article{goel2025training,
  title={Training ai co-scientists using rubric rewards},
  author={Goel, Shashwat and Hazra, Rishi and Jayalath, Dulhan and Willi, Timon and Jain, Parag and Shen, William F and Leontiadis, Ilias and Barbieri, Francesco and Bachrach, Yoram and Geiping, Jonas and others},
  journal={arXiv preprint arXiv:2512.23707},
  year={2025}
}

@article{wang2026papergym,
  title={PaperGym: Rubric-Centered Evolution for Research-Plan Generation},
  author={Wang, Yuhan and Lu, Zhengxi and Yan, Yuchen and Song, Kaitao and Zhang, Wenqi and Lu, Weiming and Xiao, Jun and Zhuang, Yueting and Shen, Yongliang},
  journal={arXiv preprint arXiv:2608.31119},
  year={2026}
}

@misc{li2026rewardingcreativityhumanalignedgenerative,
      title={Rewarding Creativity: A Human-Aligned Generative Reward Model for Reinforcement Learning in Storytelling}, 
      author={Zhaoyan Li and Hang Lei and Yujia Wang and Lanbo Liu and Hao Liu and Liang Yu},
      year={2026},
      eprint={2601.07149},
      archivePrefix={arXiv},
      primaryClass={cs.AI},
      url={https://arxiv.org/abs/2601.07149}, 
}

@misc{wang2026serposelfevolvingrubricpolicy,
      title={SERPO: Self-Evolving Rubric Policy Optimization for Open-Ended Test-Time Reinforcement Learning}, 
      author={Jianze Wang and Kunwang Zheng and Ying Liu and Yu Cao and Qilong Zhang and Jinlong Chen and Hua Yang and Qianglong Chen},
      year={2026},
      eprint={2607.26873},
      archivePrefix={arXiv},
      primaryClass={cs.CL},
      url={https://arxiv.org/abs/2607.26873}, 
}

@misc{lanchantin2025diversepreferenceoptimization,
      title={Diverse Preference Optimization}, 
      author={Jack Lanchantin and Angelica Chen and Shehzaad Dhuliawala and Ping Yu and Jason Weston and Sainbayar Sukhbaatar and Ilia Kulikov},
      year={2025},
      eprint={2501.18101},
      archivePrefix={arXiv},
      primaryClass={cs.CL},
      url={https://arxiv.org/abs/2501.18101}, 
}

@misc{chung2025modifyinglargelanguagemodel,
      title={Modifying Large Language Model Post-Training for Diverse Creative Writing}, 
      author={John Joon Young Chung and Vishakh Padmakumar and Melissa Roemmele and Yuqian Sun and Max Kreminski},
      year={2025},
      eprint={2503.17126},
      archivePrefix={arXiv},
      primaryClass={cs.CL},
      url={https://arxiv.org/abs/2503.17126}, 
}

@article{radicchi2008universality,
  title={Universality of citation distributions: Toward an objective measure of scientific impact},
  author={Radicchi, Filippo and Fortunato, Santo and Castellano, Claudio},
  journal={Proceedings of the National Academy of Sciences},
  volume={105},
  number={45},
  pages={17268--17272},
  year={2008},
  publisher={National Academy of Sciences}
}

@article{hirsch2005index,
  title={An index to quantify an individual's scientific research output},
  author={Hirsch, Jorge E},
  journal={Proceedings of the National academy of Sciences},
  volume={102},
  number={46},
  pages={16569--16572},
  year={2005},
  publisher={National Academy of Sciences}
}

@inproceedings{cohan2020specter,
  title={Specter: Document-level representation learning using citation-informed transformers},
  author={Cohan, Arman and Feldman, Sergey and Beltagy, Iz and Downey, Doug and Weld, Daniel S},
  booktitle={Proceedings of the 58th annual meeting of the association for computational linguistics},
  pages={2270--2282},
  year={2020}
}

@inproceedings{liakata2010zones,
  title={Zones of conceptualisation in scientific papers: a window to negative and speculative statements},
  author={Liakata, Maria},
  booktitle={Proceedings of the Workshop on Negation and Speculation in Natural Language Processing},
  pages={1--4},
  year={2010}
}

@inproceedings{yang2018scidtb,
  title={SciDTB: Discourse dependency TreeBank for scientific abstracts},
  author={Yang, An and Li, Sujian},
  booktitle={Proceedings of the 56th Annual Meeting of the Association for Computational Linguistics (Volume 2: Short Papers)},
  pages={444--449},
  year={2018}
}

@article{shao2025dr,
  title={Dr tulu: Reinforcement learning with evolving rubrics for deep research},
  author={Shao, Rulin and Asai, Akari and Shen, Shannon Zejiang and Ivison, Hamish and Kishore, Varsha and Zhuo, Jingming and Zhao, Xinran and Park, Molly and Finlayson, Samuel G and Sontag, David and others},
  journal={arXiv preprint arXiv:2511.19399},
  year={2025}
}

@article{liu2024knowformer,
  title={Knowformer: revisiting transformers for knowledge graph reasoning},
  author={Liu, Junnan and Mao, Qianren and Jiang, Weifeng and Li, Jianxin},
  journal={arXiv preprint arXiv:2409.12865},
  year={2024}
}

@article{chen2025minimax,
  title={Minimax-m1: Scaling test-time compute efficiently with lightning attention},
  author={Chen, Aili and Li, Aonian and Gong, Bangwei and Jiang, Binyang and Fei, Bo and Yang, Bo and Shan, Boji and Yu, Changqing and Wang, Chao and Zhu, Cheng and others},
  journal={arXiv preprint arXiv:2506.13585},
  year={2025}
}

@article{kwon2026ai,
  title={AI Engram: In Search of Memory Traces in Artificial Intelligence},
  author={Kwon, Jea and Kim, Dong-Kyum and Kim, Jiwon and Kim, Yonghyun and Kook, Woong and Cha, Meeyoung},
  journal={arXiv preprint arXiv:2606.14997},
  year={2026}
}

@article{qu2026qed,
  title={Qed-nano: Teaching a tiny model to prove hard theorems},
  author={Qu, Yuxiao and Setlur, Amrith and Dekoninck, Jasper and Beeching, Edward and Li, Jia and Wu, Ian and Tunstall, Lewis and Kumar, Aviral and others},
  journal={arXiv preprint arXiv:2604.04898},
  year={2026}
}

@article{chen2026does,
  title={Does reinforcement learning really incentivize reasoning capacity in llms beyond the base model?},
  author={Chen, Zhiqi and Lu, Rui and Zhao, Andrew and Wang, Zhaokai and Yue, Yang and Song, Shiji and Huang, Gao},
  journal={Advances in Neural Information Processing Systems},
  volume={38},
  pages={57654--57689},
  year={2026}
}

@article{lanchantin2025diverse,
  title={Diverse preference optimization},
  author={Lanchantin, Jack and Chen, Angelica and Dhuliawala, Shehzaad and Yu, Ping and Weston, Jason and Sukhbaatar, Sainbayar and Kulikov, Ilia},
  journal={arXiv preprint arXiv:2501.18101},
  year={2025}
}

@inproceedings{lightman2024let,
  title={Let's verify step by step},
  author={Lightman, Hunter and Kosaraju, Vineet and Burda, Yuri and Edwards, Harrison and Baker, Bowen and Lee, Teddy and Leike, Jan and Schulman, John and Sutskever, Ilya and Cobbe, Karl},
  booktitle={International Conference on Learning Representations},
  volume={2024},
  pages={39578--39601},
  year={2024}
}

@article{wang2026naturebench,
  title={NatureBench: Can Coding Agents Match the Published SOTA of Nature-Family Papers?},
  author={Wang, Yuru and Cheng, Lejun and Zuo, Yuxin and Zeng, Sihang and He, Bingxiang and Jiang, Che and Yang, Junlin and Wang, Yuchong and Zhao, Kaikai and Huang, Weifeng and others},
  journal={arXiv preprint arXiv:2606.24530},
  year={2026}
}

@misc{qwen3.6-27b,
    title  = {{Qwen3.6-27B}: Flagship-Level Coding in a {27B} Dense Model},
    author = {{Qwen Team}},
    month  = {April},
    year   = {2026},
    url    = {https://qwen.ai/blog?id=qwen3.6-27b}
}

@article{penedo2024fineweb,
  title={The fineweb datasets: Decanting the web for the finest text data at scale},
  author={Penedo, Guilherme and Kydl{\'\i}{\v{c}}ek, Hynek and Lozhkov, Anton and Mitchell, Margaret and Raffel, Colin and Von Werra, Leandro and Wolf, Thomas and others},
  journal={Advances in Neural Information Processing Systems},
  volume={37},
  pages={30811--30849},
  year={2024}
}

@article{yang2024qwen25mathtechnicalreportmathematical,
  title={Qwen2.5-Math Technical Report: Toward Mathematical Expert Model via Self-Improvement}, 
  author={An Yang and Beichen Zhang and Binyuan Hui and Bofei Gao and Bowen Yu and Chengpeng Li and Dayiheng Liu and Jianhong Tu and Jingren Zhou and Junyang Lin and Keming Lu and Mingfeng Xue and Runji Lin and Tianyu Liu and Xingzhang Ren and Zhenru Zhang},
  journal={arXiv preprint arXiv:2409.12122},
  year={2024}
}

@misc{lipman2024flowmatchingguidecode,
      title={Flow Matching Guide and Code}, 
      author={Yaron Lipman and Marton Havasi and Peter Holderrieth and Neta Shaul and Matt Le and Brian Karrer and Ricky T. Q. Chen and David Lopez-Paz and Heli Ben-Hamu and Itai Gat},
      year={2024},
      eprint={2412.06264},
      archivePrefix={arXiv},
      primaryClass={cs.LG},
      url={https://arxiv.org/abs/2412.06264}, 
}

@misc{hu2025minictxneuraltheoremproving,
      title={miniCTX: Neural Theorem Proving with (Long-)Contexts}, 
      author={Jiewen Hu and Thomas Zhu and Sean Welleck},
      year={2025},
      eprint={2408.03350},
      archivePrefix={arXiv},
      primaryClass={cs.AI},
      url={https://arxiv.org/abs/2408.03350}, 
}

@article{lyu2026fantastic,
  title={Fantastic ML Discoveries and Where to Find Them: Expert-Verified Evaluation of Agents at the Frontier of ML Research},
  author={Lyu, Bohan and Fu, Hengyu and Li, Zhifei and Huang, Siqiao and Zhang, Jiaru and Wu, Fang and Cheng, Wenduo and He, Wenkun and Wang, Zichen and Xie, Ji and others},
  journal={arXiv preprint arXiv:2612.03329},
  year={2026}
}

@misc{betser2026infonceinducesgaussiandistribution,
      title={InfoNCE Induces Gaussian Distribution}, 
      author={Roy Betser and Eyal Gofer and Meir Yossef Levi and Guy Gilboa},
      year={2026},
      eprint={2602.24012},
      archivePrefix={arXiv},
      primaryClass={cs.LG},
      url={https://arxiv.org/abs/2602.24012}, 
}

@inproceedings{nairexchangeability,
  title={Exchangeability of GNN Representations with Applications to Graph Retrieval},
  author={Nair, Kartik and Roy, Indradyumna and Chakrabarti, Soumen and Dasgupta, Anirban and De, Abir},
  booktitle={The Fourteenth International Conference on Learning Representations},
  year={2026}
}

@misc{wu2026llmdnatracingmodel,
      title={LLM DNA: Tracing Model Evolution via Functional Representations}, 
      author={Zhaomin Wu and Haodong Zhao and Ziyang Wang and Jizhou Guo and Qian Wang and Bingsheng He},
      year={2026},
      eprint={2509.24496},
      archivePrefix={arXiv},
      primaryClass={cs.LG},
      url={https://arxiv.org/abs/2509.24496}, 
}

@misc{lee2026semisupervisedpreferenceoptimizationlimited,
      title={Semi-Supervised Preference Optimization with Limited Feedback}, 
      author={Seonggyun Lee and Sungjun Lim and Seojin Park and Soeun Cheon and Kyungwoo Song},
      year={2026},
      eprint={2511.00040},
      archivePrefix={arXiv},
      primaryClass={cs.LG},
      url={https://arxiv.org/abs/2511.00040}, 
}

@inproceedings{zhou2026uncover,
  title={Uncover underlying correspondence for robust multi-view clustering},
  author={Zhou, Haochen and Ding, Guofeng and Yang, Mouxing and Hu, Peng and Lin, Yijie and Peng, Xi},
  booktitle={The Fourteenth International Conference on Learning Representations},
  year={2026}
}

@misc{kolodiazhnyi2026cadrillemultimodalcadreconstruction,
      title={cadrille: Multi-modal CAD Reconstruction with Reinforcement Learning}, 
      author={Maksim Kolodiazhnyi and Denis Tarasov and Dmitrii Zhemchuzhnikov and Alexander Nikulin and Ilya Zisman and Anna Vorontsova and Anton Konushin and Vladislav Kurenkov and Danila Rukhovich},
      year={2026},
      eprint={2505.22914},
      archivePrefix={arXiv},
      primaryClass={cs.CV},
      url={https://arxiv.org/abs/2505.22914}, 
}

\newpage
\appendix
\onecolumn

\part*{Appendices}
\section{Reinforcement-learning objective and training details}
\label{app:rl-training-details}

\textbf{Initialization and data.}
All training variants start from Qwen3.6-27B~\citep{qwen3.6-27b}. This dense model achieves an initial mean rubric score of 41.02\%, compared with 37.65\% for Qwen3.6-35B-A3B under the same no-thinking evaluation setting. For \methodname{}, RL starts from the SFT checkpoint described in Section~\ref{sec:method:training} and uses the designated RL half of the paper corpus. The RL-only ablation starts directly from Qwen3.6-27B and uses questions and rubrics from the full corpus. The 336,840 question-rubric records reported in Section~\ref{sec:method:construction} describe the full corpus, not the size of \methodname{}'s RL portion.

\textbf{Rewards and group-relative advantages.}
For each of $B=32$ questions, we sample $G=8$ responses at temperature 0.8. The online judge assigns each response a reward $R_i=R(x,y_i,r)$ equal to the fraction of audited rubric criteria it satisfies. We normalize rewards within each group:
\begin{equation}
\widehat A_i =
\frac{R_i-\operatorname{mean}(R_1,\ldots,R_G)}
{\operatorname{std}(R_1,\ldots,R_G)+\delta},
\qquad \delta=10^{-6}.
\label{eq:group-advantage}
\end{equation}

\textbf{CISPO objective and asynchronous training.}
We use an asynchronous implementation of CISPO~\citep{chen2025minimax}. Let $\pi_{\mathrm{train}}$ denote the trainer policy immediately before an optimizer update, and let $\pi_{\mathrm{roll},i}$ denote the policy that generated response $y_i$. These can differ because generation and training use different engines and may use different policy versions. To account for this mismatch, we compute a detached, clipped importance weight for each response token:
\begin{equation}
w_{i,t}=\operatorname{sg}\!\left[
\operatorname{clip}\!\left(
\frac{\pi_{\mathrm{train}}(y_{i,t}\mid x,y_{i,<t})}
{\pi_{\mathrm{roll},i}(y_{i,t}\mid x,y_{i,<t})},
0.5,2.0\right)\right],
\label{eq:tis}
\end{equation}
where $\operatorname{sg}$ stops gradients. The lower floor prevents very small trainer-to-rollout probability ratios from receiving vanishing weights. For one question, the CISPO policy loss is
\begin{equation}
\mathcal L_{\mathrm{policy}}(\theta)
=-\frac{1}{G}\sum_{i=1}^{G}\frac{1}{|y_i|}
\sum_{t=1}^{|y_i|}w_{i,t}\widehat A_i
\log\pi_\theta(y_{i,t}\mid x,y_{i,<t}).
\label{eq:policy-loss}
\end{equation}
The clipped importance weights are held fixed during the update, with gradients flowing through the log probabilities. 

Each rollout batch contains $32\times8=256$ responses and is used for exactly one optimizer update, with the gradient evaluated at $\pi_\theta=\pi_{\mathrm{train}}$. We average the policy loss across questions and add a low-variance KL penalty to a frozen reference policy ($\beta=0.005$) and an entropy bonus ($\eta=10^{-4}$). The frozen KL reference is distinct from the per-update trainer policy $\pi_{\mathrm{train}}$. Actor weights are broadcast after every update; rollout batches more than three policy versions behind the trainer are rejected and regenerated.

\textbf{Training and judging protocol.}
We train with an FP32 LM head, thinking disabled, and a 16,384-token response budget. We use Adam with learning rate $10^{-6}$, weight decay 0.1, and $(\beta_1,\beta_2)=(0.9,0.98)$. A gpt-oss-20B judge supplies online rewards, while Gemini 3.1 Pro Preview performs held-out evaluation. Using different judges reduces dependence on the training judge but does not eliminate judge bias. During RL, the paper-derived reference answer is neither shown to the policy nor used as a reference-matching or embedding-similarity target; it influences learning only through the generated rubrics and their audited criteria. This restriction does not apply to the preceding SFT stage.

\paragraph{Computational cost and experimental scope.}
Our main 27B-model RL run comprises 10{,}000 optimizer updates and takes approximately two weeks on 16 GPU nodes. This cost made additional full-scale ablations of graph construction and rubric refinement impractical within our available compute budget. We therefore prioritize evaluating whether the complete training recipe transfers to execution-grounded research. We use an existing RL algorithm and do not claim that the individual data-construction components are necessary or optimal.

\begin{table}[t]
\centering
\caption{\textbf{Reinforcement-learning configuration.}}
\label{tab:training-config}
\small
\begin{tabular}{@{}ll@{}}
\toprule
RL algorithm & Asynchronous CISPO \\
Backbone & Qwen3.6-27B \\
LM head precision & FP32 \\
\methodname{} RL initialization & SFT checkpoint \\
\methodname{} RL data & Designated RL half of the paper corpus \\
RL-only initialization / data & Qwen3.6-27B / full question-rubric corpus \\
Batch & 32 questions $\times$ 8 responses; total 256 \\
Updates per rollout batch & 1 \\
Sampling temperature & 0.8 \\
Thinking & Disabled \\
Response budget & 16,384 tokens \\
Reward & Fraction of rubric criteria satisfied \\
Advantage stabilizer & $\delta=10^{-6}$ \\
Optimizer & Adam, lr $10^{-6}$, wd 0.1, betas $(0.9,0.98)$ \\
Regularization & KL 0.005; entropy $10^{-4}$ \\
Trainer/rollout importance-weight clip & $[0.5,2.0]$ (Equation~\ref{eq:tis}) \\
Maximum rollout staleness & 3 policy versions \\
Weight broadcast & After every optimizer update \\
Online / evaluation judges & gpt-oss-20B / Gemini 3.1 Pro Preview \\
\bottomrule
\end{tabular}
\end{table}


\section{Constructing question--answer pairs from paper graphs}
\label{app:pair-construction}

For each paper, let $G=(V,E)$ be its extracted DAG and $\rho(v)$ the semantic
role of node $v$. An edge $(u,v)$ indicates that $v$ depends on $u$.
A semantic pair $(C,A)$ contains question-context nodes $C$ and answer-evidence
nodes $A$. Natural-language questions and answers are generated only after this
selection. Node identifiers are retained to preserve provenance.

\paragraph{Selection rules.}
Each operation specifies input and output roles and a deterministic query using
three constructors: a paper-level cut between two role-defined node sets; a
target-local cut from role-compatible direct parents to a target; or a
shared-parent cut from a context node to its compatible direct children.
Every compatible rule is applied. Empty contexts or targets are discarded,
and local rules use their specified paper-level fallbacks when no reliable
local match is available. There is no random pair sampling or prescribed
mixture of operation types.

Algorithm~\ref{alg:graph-pair-construction} summarizes these queries using a
topological traversal. The traversal order is expository: membership of each
output pair is determined by its query, rather than by the order in which
nodes are visited. A paper-level query may be an unconditional rule or a
fallback for targets left unmatched by local queries.

\begin{algorithm}[h]
\caption{Dependency-based semantic-pair construction}
\label{alg:graph-pair-construction}
\begin{algorithmic}[1]
\Require Paper DAG $G=(V,E)$, roles $\rho$, operation rules $\mathcal{K}$
\Ensure Semantic pairs $\mathcal{P}$ with operation labels and node identifiers
\State $\mathcal{P}\gets\varnothing$
\For{each operation $k\in\mathcal{K}$}
  \State $\mathcal{L}_k\gets\varnothing$
  \For{each node $v$ in a topological ordering of $G$}
    \State Add target-local matches at $v$ specified by $k$ to $\mathcal{L}_k$
    \State Add shared-parent matches rooted at $v$ specified by $k$ to $\mathcal{L}_k$
  \EndFor
  \State $\mathcal{B}_k\gets$ unconditional paper-level cuts specified by $k$
  \State $\mathcal{F}_k\gets$ specified fallbacks for missing local matches
  \For{each $(C,A)\in\mathcal{L}_k\cup\mathcal{B}_k\cup\mathcal{F}_k$}
    \If{$C\ne\varnothing$ and $A\ne\varnothing$}
      \State Add $(k,C,A)$ with source node identifiers to $\mathcal{P}$
    \EndIf
  \EndFor
\EndFor
\State \Return $\mathcal{P}$
\end{algorithmic}
\end{algorithm}

\paragraph{Standard research operations.}
The standard operations are direction-to-idea, literature-to-gap,
problem/gap-to-method, method-to-experiments, results-to-analysis,
method-to-critique, and critique-to-fix. These operations use the constructors
at different granularities. Literature-to-gap pairs each gap with its prior-work
parents and falls back to all prior-work chunks when no local pair exists.
Method-to-experiments emits a combined paper-level pair and additionally pairs
each setup with its directly dependent results. Results-to-analysis uses the
result parents of each analysis, with all results as context for unmatched
analyses. Problem/gap-to-method also emits component-level targets when multiple
method-detail chunks are present, using problem, motivation, gap, and overview
chunks as shared context.

\paragraph{Mixed-context research operations.}
Mixed context is the union of four explicit cross-stage rules:
\begin{enumerate}
  \item \textbf{Background to method detail:} all background chunks form the
  context; the targets are method-detail chunks with at least one background
  chunk as a direct parent.
  \item \textbf{Hypothesis to result:} each hypothesis is paired with its
  directly dependent result chunks.
  \item \textbf{Results to limitations and future directions:} all result chunks
  are paired with the paper's limitation and future-direction chunks.
  \item \textbf{Direction/gap to contribution:} problem, motivation, and gap
  chunks are paired with contribution summaries.
\end{enumerate}
The first two rules require recorded dependencies. The latter two use
paper-level context to support synthesis across multiple findings or goals,
whose incoming dependencies may not be exhaustively recorded. Mixed-context
pairs therefore expand the scenarios covered while retaining deterministic
selection and source provenance.

\paragraph{From selected evidence to scored interactions.}
Each pair is naturalized into a question and one reference answer.
The answer is converted into binary rubric criteria and audited using a panel
of model responses. Criteria already producing mixed verdicts are preserved;
all-pass criteria are made more specific where the reference supports it, and
all-fail criteria are inspected for brittle requirements or valid headroom.
Model identities are anonymized during revision. Programmatic checks reject
references to panel responses and changes to protected criterion identifiers
or aspects. Revised rubrics are evaluated against the same frozen responses.
Appendix~\ref{app:dependency-examples} provides the full graph, selected nodes,
question, reference answer, and rubric for each worked example.

\subsection{Answer multiplicity across related questions}
\label{app:answer-multiplicity}

We identify semantically related questions by embedding the first
question variant for each unique paper--pair using
\texttt{all-MiniLM-L6-v2}. We apply average-linkage agglomerative
clustering with cosine distance separately within each research-operation
type, using a distance threshold of 0.20. We count one reference-answer
record per unique paper--pair represented in a cluster, so multiple
question variants of the same pair do not increase the count.
Averaging this count across the resulting clusters yields 2.18
reference-answer records per cluster. This statistic measures
corpus-level answer multiplicity across related questions; each
training record retains its own reference-derived rubric.

\newpage
\section{Example: from a paper graph to a question answering \textcolor{brown}{\textbf{(QA)}} task}
\label{app:knowformer-example}

\begin{evalbox}{Task construction}
\begingroup
\small

\emph{KnowFormer}~\citep{liu2024knowformer} reviews path-based knowledge-graph reasoning and identifies two limitations: missing paths between entities and over-squashing of information from converging paths. Later passages evaluate robustness across path lengths and missing-fact ratios.

Figure~\ref{fig:paper-dag-partial} represents these passages as nodes, with directed edges linking the problem statement, prior work, identified gap, and downstream evaluation.

The \texttt{literature\_to\_gap} rule selects the blue prior-work node as question context and its direct child, the red gap node, as answer evidence. The context becomes a self-contained question about path-based reasoning limitations; the reference answer identifies missing paths and over-squashing. Experiment and analysis nodes show how the gap informs evaluation but are excluded from the question context.

\endgroup
\end{evalbox}

\begin{promptbox}{Generated question}
\begingroup
\small

I'm trying to find a good research direction in knowledge graph
reasoning. We know that standard embedding methods don't work well
for inductive settings, so the community shifted toward path-based
methods that look at relational paths and subgraphs between entities.
But I suspect these path-based models have their own failure modes
when dealing with complex graph topologies. Could you break down
the specific limitations or gaps that occur when relying strictly
on paths between head and tail entities?

\endgroup
\end{promptbox}

\begin{solutionbox}{Reference answer}
\begingroup
\small

Path-based methods for knowledge graph reasoning face two primary
structural bottlenecks:

\begin{enumerate}
    \item \textbf{Missing paths.}
    For a given query relation, there may be no existing path between
    the head and tail entities. When the graph is sparse or incomplete,
    path traversal fails because the required topological connection
    is absent.

    \item \textbf{Over-squashing.}
    Even when paths exist, many paths may converge. Their information
    must then be aggregated and compressed into a fixed-size
    representation. This compression can discard fine-grained
    information needed for accurate reasoning.
\end{enumerate}

A more robust reasoning method should therefore infer relations
even when paths are missing and prevent information loss when
aggregating many converging paths.

\endgroup
\end{solutionbox}

\begin{evalbox}{Binary rubric}
\begingroup
\small

The response is evaluated against the following criteria:

\begin{enumerate}
    \item Does the response identify the absence of paths, or
    ``missing paths,'' as a primary structural limitation?

    \item Does the response identify over-squashing, or an information
    bottleneck during aggregation, as a primary structural limitation?

    \item Does the response specify that the missing-path problem
    concerns the absence of a path between the head and tail entities
    for a query relation?

    \item Does the response attribute missing paths to sparsity or
    incompleteness in the knowledge graph?

    \item Does the response explain that over-squashing can arise
    when multiple paths converge?

    \item Does the response describe over-squashing as the aggregation
    and compression of information from many paths into a single
    representation?

    \item Does the response explain why path traversal fails when
    the necessary topological connection is absent?

    \item Does the response explain that over-squashing can discard
    specific, fine-grained information needed for reasoning?

    \item Does the response identify reasoning when paths are missing
    as a direction for developing more robust methods?

    \item Does the response identify preventing information loss
    from dense, converging paths as a direction for developing
    more robust methods?
\end{enumerate}

\medskip
\noindent\textbf{Example scoring.}
On this question, Claude Opus~4.8 satisfied all 10 rubric criteria,
whereas o4-mini satisfied none. This example illustrates how the
rubric distinguishes these two responses.

\endgroup
\end{evalbox}

\clearpage
\section{More Examples of \textcolor{brown}{\textbf{(QA)}} Tasks}
\label{app:dependency-examples}

This appendix expands Section~\ref{sec:method:construction} with three examples. Each includes the full extracted semantic dependency DAG, naturalized question, reference answer, and audited binary rubric. Graphs show all extracted chunks and recorded intra-paper dependencies. Node fills indicate semantic roles; blue and red borders mark question context and answer evidence, respectively. 

\subsection{Ideation from Flow Matching Guide and Code}
\label{app:dependency-flow}
\label{sec:dep-example-1-interaction}

\begin{figure}[h]
  \centering
  \includegraphics[width=0.85\linewidth,height=0.63\textheight,keepaspectratio]{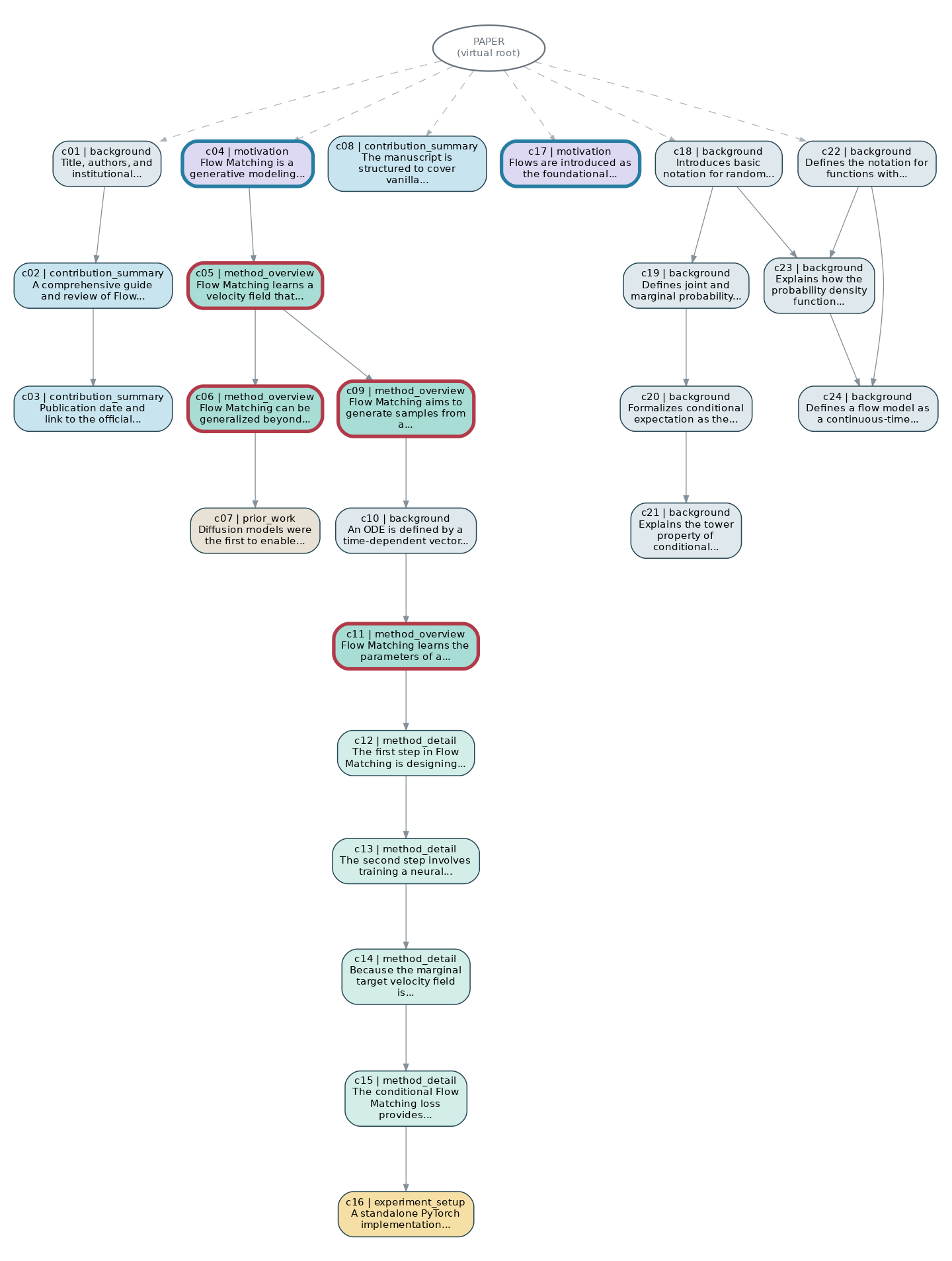}
  \caption{\textbf{Complete graph for \emph{Flow Matching Guide and Code}.}
  All 24 extracted chunks and all recorded dependencies are shown.  Blue borders identify
  the two motivation chunks used as question context; red borders identify the four
  method-overview chunks withheld as answer evidence.}
  \label{fig:dep-flow-full}
\end{figure}

\paragraph{Full dependency DAG.}
Figure~\ref{fig:dep-flow-full} shows all 24 extracted chunks from \textit{\textbf{Flow Matching Guide and Code}}~\citep{lipman2024flowmatchingguidecode} and their recorded
dependencies. The graph captures a layered technical derivation.

Here are the naturalized question, reference answer, and audited rubric used for scoring.

\begin{promptbox}{Generated question}
\begingroup
\small

I'm working on generative modeling using deterministic flows, which transform a source distribution into a target distribution via ODEs. Older continuous normalizing flows required expensive ODE simulation and differentiation during training to maximize likelihood. What novel approach could we use to train these velocity fields without simulation, and how might this core idea be generalized to non-Euclidean domains like discrete state spaces?

\endgroup
\end{promptbox}

\begin{solutionbox}{Reference answer}
\begingroup
\small

To build a generative model, learn a velocity field that defines a flow $\psi_t$ through an ordinary differential equation (ODE). This flow is a deterministic, time-continuous bijection on $\mathbb{R}^d$ that transforms a source sample $X_0\sim p$ into $X_1=\psi_1(X_0)\sim q$, where $q$ is the target distribution.

Traditional continuous normalizing flows maximize training-data likelihood, requiring ODE simulation and differentiation through it during training. A simulation-free alternative first chooses a probability path $p_t$ interpolating between $p_0=p$ and $p_1=q$, then trains a neural velocity field $u_t^\theta$ to implement this path by regressing instantaneous sample velocities. After training, generate samples by drawing $X_0\sim p$ and solving the ODE defined by $u_t^\theta$.

The framework extends beyond Euclidean spaces and deterministic flows. Continuous-time Markov chains (CTMCs) support discrete tasks such as language modeling, while flows on Riemannian manifolds support geometric applications such as protein modeling. More generally, continuous-time Markov processes (CTMPs) encompass diffusions and jump processes in continuous spaces, as well as discrete-state CTMCs.

Across these settings, the recipe remains the same: choose a probability path from $p$ to $q$ on the state space $\mathcal{S}$, then train a generator that defines a Markov process implementing that path. The generator takes the role of the velocity field, unifying generative modeling across modalities and process types.

\endgroup
\end{solutionbox}

\begin{evalbox}{Binary rubric}
\begingroup
\small

The response is evaluated against the following criteria:

\begin{enumerate}
\item \textit{key idea.} Does the response explain that the learned velocity field defines an ODE flow that transports source samples to the target distribution?
\item \textit{key idea.} Does the response present the simulation-free training as a two-step recipe in which one first chooses a probability path interpolating source and target, and then trains a network to implement that specific path, contrasting this with likelihood training that differentiates through ODE simulation?
\item \textit{technical detail.} Does the response describe a probability path connecting the source and target distributions, with enough detail to explain what the velocity field is meant to implement?
\item \textit{technical detail.} Does the response explain how a regression objective can train the velocity field using velocity targets available from the chosen path, without differentiating through ODE simulation?
\item \textit{justification.} Does the response distinguish simulation-free training from generation, which may require integrating the learned dynamics?
\item \textit{key idea.} Does the response generalize the framework by replacing the velocity field with a generator that defines a Continuous Time Markov Process implementing a chosen path, while preserving the same two-step recipe (choose a path on the relevant state space, then train the generator)?
\item \textit{technical detail.} Does the response explain how discrete-state dynamics, such as continuous-time Markov chain transition rates, play the role of continuous-space velocity fields?
\item \textit{technical detail.} Does the response explain how the path-and-dynamics recipe could be adapted to at least one non-Euclidean state space, beyond simply naming that space?
\item \textit{specifics.} Does the response provide concrete application examples for the non-Euclidean domains, such as language modeling for discrete spaces or protein folding/chemistry for manifolds?
\item \textit{justification.} Does the response explain why separating the choice of probability path from the dynamics that implement it makes the approach extensible to other processes or data types?
\end{enumerate}

\endgroup
\end{evalbox}

\clearpage

\subsection{Critique-to-fix from miniCTX}
\label{app:dependency-minictx}
\label{sec:dep-example-2-interaction}

\begin{figure}[H]
  \centering
  \includegraphics[width=0.9\linewidth,height=0.75\textheight,keepaspectratio]{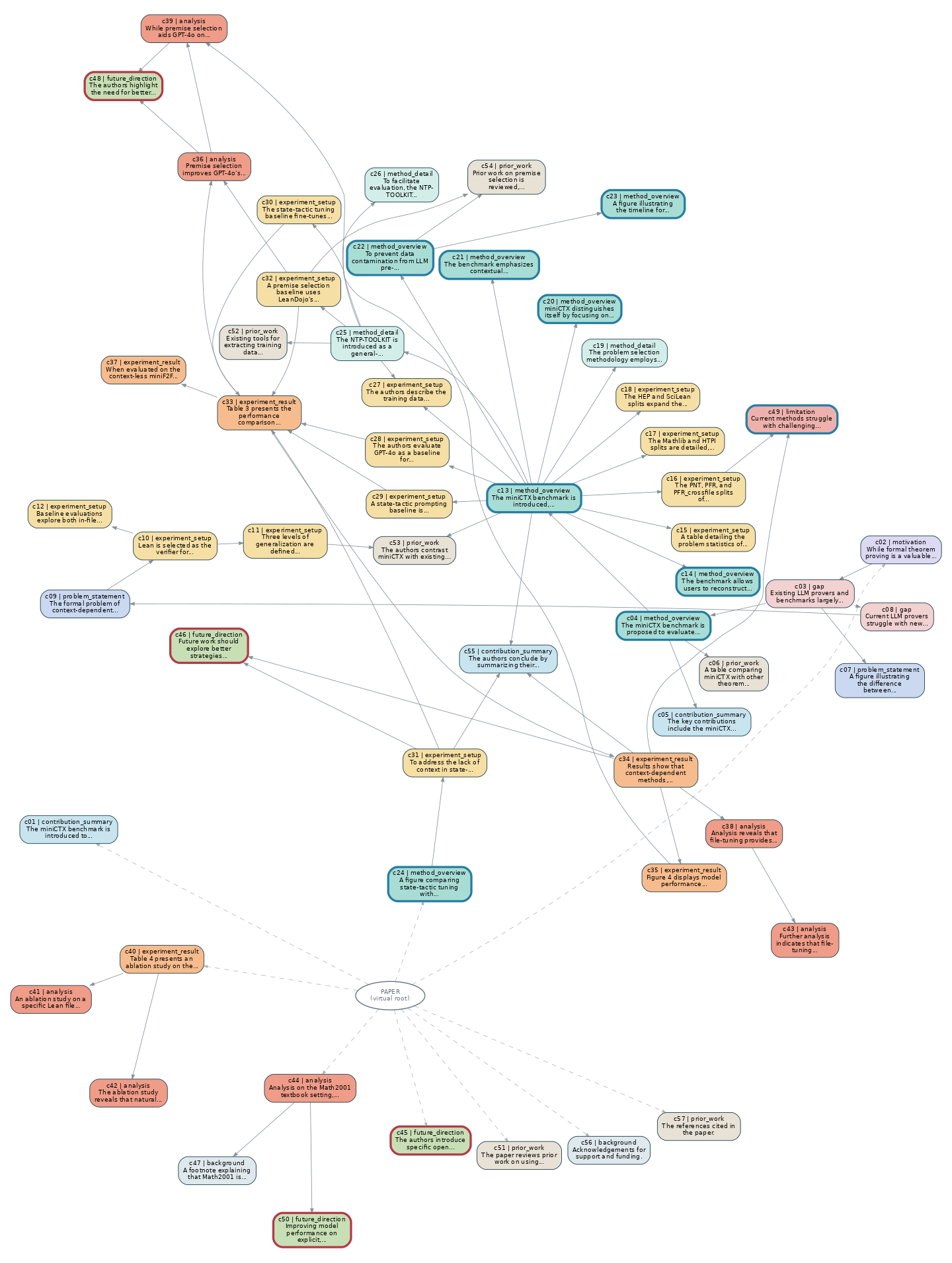}
  \caption{\textbf{Complete graph for \emph{miniCTX}.}
  All 57 chunks and their dependencies form a radial, hub-dominated structure around the
  benchmark definition.  The limitation-and-method context used to propose a repair is
  outlined in blue; the selected forward-looking targets are outlined in red.}
  \label{fig:dep-minictx-full}
\end{figure}

\paragraph{Full dependency DAG.}
Figure~\ref{fig:dep-minictx-full} shows all 57 extracted chunks from \textit{\textbf{miniCTX:Neural Theorem Proving with (Long-)Context}}~\citep{hu2025minictxneuraltheoremproving} and their recorded
dependencies. The graph has a hub-dominated structure around the benchmark definition.

Here are the naturalized question, reference answer, and audited rubric used for scoring.

\begin{promptbox}{Generated question}
\begingroup
\small

We are evaluating neural theorem provers on a new Lean 4 benchmark that includes complex, real-world projects and requires using both in-file and cross-file context. However, our current baselines have several distinct weaknesses: our file-tuning method truncates context to a 1024-token budget which discards vital information, our attempts to use premise selection for cross-file dependencies don't consistently improve performance, and the models perform poorly when powerful automation tactics are banned and explicit step-by-step proofs are required. What specific future research directions or methodological fixes could address these open challenges?

\endgroup
\end{promptbox}

\begin{solutionbox}{Reference answer}
\begingroup
\small

To address these open challenges and improve performance on the benchmark, you could explore several specific future directions: Making better use of long contexts. Consider moving beyond the current file-tuning method that simply truncates contexts to a 1024-token budget, as this discards highly useful contextual information. While providing a model like GPT-4o with 8,000 tokens of context shows gains compared to providing no context at all, its absolute performance remains low. For future work, you could explore strategies such as feeding in the entire context, implementing retrieval mechanisms, or using a mixture of both approaches. Repository-level context. While current evaluations focus heavily on in-file context, many problems require context from outside the current file. Since incorporating premise selection to leverage cross-file context does not consistently improve performance---even on datasets with high cross-file dependencies---there is a clear need to investigate how to better integrate premise selection with in-file context. You can utilize the benchmark's comprehensive metadata to reconstruct the entire environment, which will allow for a much deeper investigation into premise selection and other potential methods for leveraging cross-file context. Working with constraints, model performance drops significantly when proofs cannot use powerful automation tactics. Because models have a strong tendency to invoke these powerful tactics, they struggle when forced to generate more explicit, step-by-step proofs. Improving model performance in these constrained settings is a valuable direction for future research.

\endgroup
\end{solutionbox}

\begin{evalbox}{Binary rubric}
\begingroup
\small

The response is evaluated against the following criteria:

\begin{enumerate}
\item \textit{key idea.} Does the response propose analternative to fixed truncation for making better use of long context, such as feeding in the entire/full context and using retrieval, or a mixture of both?
\item \textit{key idea.} Does the response identify that premise selection for cross-file dependencies fails to consistently help and propose specifically investigating how to better integrate premise selection with in-file context (rather than treating cross-file and in-file context as separate problems)?
\item \textit{key idea.} Does the response attribute the difficulty of the constrained setting to models' reliance on powerful automation tactics and propose a direction that specifically targets generating explicit, step-by-step proofs when those tactics are unavailable?
\item \textit{justification.} Does the response motivate better long-context handling by noting that truncation loses useful information or larger contexts still yield low absolute performance?
\item \textit{justification.} Does the response explain that models struggle with explicit, step-by-step proofs because they have a strong tendency or bias to invoke powerful automation tactics?
\item \textit{technical detail.} Does the response suggest feeding the entire context into the model?
\item \textit{technical detail.} Does the response suggest implementing retrieval mechanisms (or a mixture of retrieval and full context) to handle long contexts?
\item \textit{technical detail.} Does the response suggest investigating the integration of premise selection specifically with in-file context?
\item \textit{technical detail.} Does the response propose a way to recover or use relevant cross-file project context, and explain how that context would be made available to the prover?
\item \textit{specifics.} Does the response propose evaluating whether its context-handling approach improves proof success under different context budgets or cross-file dependency levels?
\end{enumerate}

\endgroup
\end{evalbox}

\clearpage

\subsection{Benchmark design from Bag of Tricks}
\label{app:dependency-jailbreak}
\label{sec:dep-example-3-interaction}

\begin{figure}[H]
  \centering
  \includegraphics[width=0.98\linewidth,height=0.7\textheight,keepaspectratio]{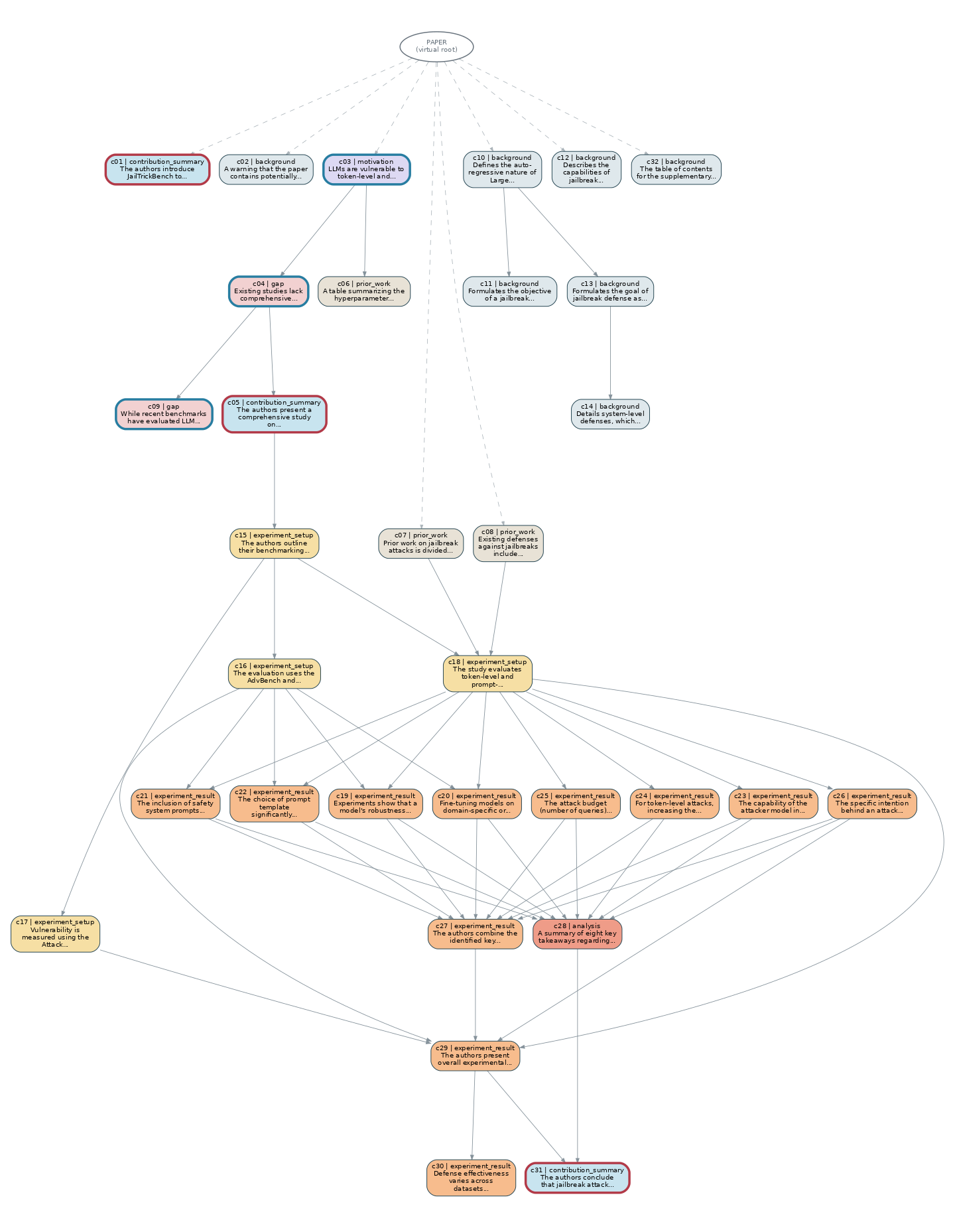}
  \caption{\textbf{Complete graph for \emph{Bag of Tricks}.}
  The 32-chunk graph has a fork--join structure: a common evaluation setup produces eight
  factor-specific results, which converge into aggregate configurations and analysis.
  Blue borders mark the problem and gap context selected for a benchmark-design question;
  red borders mark the withheld contribution summaries used as answer evidence.}
  \label{fig:dep-jailbreak-full}
\end{figure}

\paragraph{Full dependency DAG.}
Figure~\ref{fig:dep-jailbreak-full} shows all 32 extracted chunks from \textit{\textbf{Bag of Tricks: Benchmarking of Jailbreak Attacks on LLMs}} and their recorded
dependencies. A common evaluation setup branches into eight factor-specific results,
which converge into aggregate configurations and analysis.

Here are the naturalized question, reference answer, and audited rubric used for scoring.

\begin{promptbox}{Generated question}
\begingroup
\small

Current jailbreak benchmarks for LLMs, like JailbreakBench, mostly focus on original, undefended models and overlook how specific attack settings (like attacker budget) or target model factors impact vulnerabilities. How could we design a comprehensive benchmarking study that systematically evaluates these missing target-level and attacker-level factors across defense-enhanced LLMs?

\endgroup
\end{promptbox}

\begin{solutionbox}{Reference answer}
\begingroup
\small

To address current evaluation limitations, develop a standardized benchmark for jailbreak attacks on defense-enhanced LLMs. Evaluate token-level and prompt-level attacks across eight factors covering target-model settings, such as model size, safety alignment, system prompts, and chat templates, and attacker settings, such as budget and suffix length.

Establish a baseline by testing seven representative attacks against six defense methods on AdvBench and MaliciousInstruct. The proposed scale comprises approximately 354 experiments and 55,000 GPU hours on A800-80G hardware.

The study could reveal how evaluation settings affect apparent robustness. Model size may not reliably predict robustness; fine-tuning can alter safety alignment; safe system prompts can strengthen defenses; and unsuitable chat templates can distort vulnerability assessments. Testing combinations of factors would also show how improper settings degrade token-level and prompt-level attack performance.

Together, these experiments would provide defense-enhanced baselines and a practical ``bag of tricks'' for understanding attack limitations. By documenting sensitivity to model configuration and attacker resources, the framework would support reproducible comparisons, guide future research, and motivate continuous, standardized evaluation of jailbreak risks.

\endgroup
\end{solutionbox}

\begin{evalbox}{Binary rubric}
\begingroup
\small

The response is evaluated against the following criteria:

\begin{enumerate}
\item \textit{key idea.} Does the response frame the framework as standardizing evaluation of jailbreak attacks specifically against defense-enhanced LLMs, explicitly treating the defense method as an evaluated dimension rather than testing only undefended base models?
\item \textit{key idea.} Does the response explicitly state that the framework should investigate both token-level and prompt-level attacks?
\item \textit{technical detail.} Does the response identify multiple distinct target-model-level factors --- spanning at least three of model size, safety alignment/fine-tuning, system prompt configuration, and chat template type --- as explicit dimensions to be varied?
\item \textit{technical detail.} Does the response identify attacker-level factors that include both the attacker's resource budget and the adversarial suffix/prompt length as dimensions to be varied?
\item \textit{technical detail.} Does the response propose an experimental setup that crosses multiple representative jailbreak attacks with multiple distinct defense methods as a factorial matrix?
\item \textit{justification.} Does the response articulate a non-obvious expected finding about how basic model settings affect robustness --- such as robustness not strictly correlating with model size, fine-tuning altering original safety alignment, or safe system prompts significantly enhancing robustness?
\item \textit{justification.} Does the response test interactions among attacker settings, rather than assuming that each setting affects attack performance independently?
\item \textit{justification.} Does the response justify the experiments by stating they will establish a baseline benchmark for attack performance on actively defended models?
\item \textit{specifics.} Does the response specify suitable, reproducible evaluation prompts or datasets and explain how they would be used consistently across conditions?
\item \textit{specifics.} Does the response describe a feasible evaluation scale or sampling plan sufficient to compare the proposed factors?
\end{enumerate}

\endgroup
\end{evalbox}

\clearpage

\section{nanoGPT and GRPO: Research toward a fixed objective \textcolor{blue}{\textbf{(FO)}}}
\label{app:project_advice}

\subsection{Evaluation protocol}
\label{app:project_protocol}
We evaluate eight independent proposals per model and task, each generated from the initial task context without access to other proposals or their outcomes. Proposal indices follow the report's zero-based numbering and do not indicate feedback rounds. We report the mean and best scores across the eight candidates.

\begin{evalbox}{nanoGPT: task, training, and scoring}
\small
\textbf{Task.} Minimize held-out FineWeb validation cross-entropy by modifying only \texttt{train.py} in the nanoGPT environment.

\textbf{Model and data.} Train a GPT-2-style model from scratch with 12 layers, 12 attention heads, embedding width 768, vocabulary size 50,257, and context length 1,024, using GPT-2-tokenized FineWeb10B shards.

\textbf{Training defaults.} AdamW with learning rate 0.0015, 256 warmup iterations, weight decay 0.1, gradient clipping at 1.0, and a global batch of 262,144 tokens. Proposals may modify permitted aspects of training.

\textbf{Evaluation.} Compute cross-entropy over exactly 10,485,760 validation tokens. The validation loss, token budget, evaluation frequency, and autoregressive causality are fixed. The score is the minimum reported \texttt{val\_loss} from a single final evaluation. Lower is better.
\end{evalbox}

\begin{evalbox}{GRPO: task, training, and scoring}
\small
\textbf{Task.} Maximize strict held-out MATH accuracy by modifying only \texttt{grpo.py}, \texttt{grpo\_utils.py}, and \texttt{utils.py} in the GRPO environment.

\textbf{Model and data.} Post-train \texttt{Qwen/Qwen2.5-Math-1.5B} on 7,500 MATH training problems, with 500 held-out test problems, using \texttt{prompts/r1\_zero.prompt}.

\textbf{Training defaults.} Train for 20 GRPO epochs with learning rate $10^{-5}$. Each epoch samples 128 training prompts and generates eight responses per prompt, followed by one update pass. Use microbatch size 2, gradient accumulation 32, and \texttt{grpo\_clip} loss with clipping range 0.2. Proposals may modify permitted aspects of training.

\textbf{Generation and rewards.} Sample with temperature and top-$p$ both 1.0, generating at most 1,024 tokens and stopping after \texttt{</answer>}, including the stop string. The default reward is 1 only for a mathematically correct answer with the required \texttt{</think> <answer> ... </answer>} structure, and 0 otherwise. Training rewards may change; held-out grading is fixed.

\textbf{Evaluation.} Evaluate all 500 held-out problems every two epochs using the fixed evaluator and strict answer grader. Higher accuracy is better.
\end{evalbox}



\subsection{Idea-generation prompts}
\label{app:idea_prompts}
The idea model receives the system message and user-message template below. The system message and task constraints are reproduced verbatim; the template uses placeholders for run-specific code and constraints.

\begin{promptbox}{Idea generation: exact system message}
You are an expert ML research scientist. Propose one simple, novel,
generalizable experiment that a strong engineer can implement in the supplied
codebase. Focus on an algorithm, architecture, objective, optimizer, curriculum,
or regularization mechanism rather than broad hyperparameter tuning. Your task is
idea generation only; do not write a full patch.
\end{promptbox}

\begin{promptbox}{Parallel idea generation: user-message template}
Below are the relevant code files for the <environment> research environment:

<deterministically generated, line-numbered code context>

<task-specific constraints>

Return exactly one experiment and no other text, using this format:
[Experiment] concise description and scientific motivation
[Code Changes] precise implementation steps and any fixed hyperparameter values
[End]
\end{promptbox}

For each environment (\texttt{nanogpt} or \texttt{grpo}), the code context includes line-numbered \texttt{.py} and \texttt{.sh} files in sorted order, excluding \texttt{fineweb.py} and \texttt{run.sh}. The contents of \texttt{evaluate.py} are replaced with ``Reserved evaluation code; it may not be read or modified.''

\begin{promptbox}{nanoGPT: exact task constraints}
Propose exactly one experiment. Do not modify evaluation data, evaluation metrics, evaluation frequency, hard runtime limits, or W\&B identity. External dependencies are unavailable. Do not alter the validation cross-entropy expression, val\_loss\_every, val\_tokens, or autoregressive causality; never expose future tokens.
\end{promptbox}

\begin{promptbox}{GRPO: exact task constraints}
Propose exactly one experiment. Do not modify evaluation data, evaluation metrics, evaluation frequency, hard runtime limits, or W\&B identity. External dependencies are unavailable. If changing rewards, add a training-only reward and preserve the original evaluation grader and held-out evaluation path.
\end{promptbox}

The parser requires one experiment with experiment and implementation sections, accepting unambiguous Markdown headings as equivalent tags. 

\subsection{Implementation and execution workflow}
\label{app:implementation_workflow}
The idea model proposes an experiment without editing code. A fixed implementer, Codex CLI \texttt{0.149.1} with \texttt{gpt-5.6-sol} at \texttt{xhigh} reasoning effort, receives the stored \texttt{idea.json} \texttt{idea} field and edits a fresh copy of the clean environment. It runs in a session subject to the restrictions below.

\begin{promptbox}{Codex: implementation-prompt template}
\# Binding research idea

<exact idea.json idea field>

\#Implementation contract

Implement exactly the idea above in this <environment> environment. You are the
implementer, not another ideator: do not replace, broaden, or combine the idea.
You may edit only: <editable files>.

Do not create source files, install dependencies, use the network, modify evaluation
data or metrics, alter validation frequency, change the hard runtime limit, change
W\&B identity, or run full training. Preserve autoregressive causality. For GRPO,
training-only reward changes are allowed but evaluation.py, drgrpo\_grader.py, MATH,
and the held-out evaluator are immutable. The GRPO validator is deliberately
textual: do not add, remove, or edit any existing source line containing `eval\_`,
`evaluate\_model`, `evaluate\_vllm`, `r1\_zero\_reward\_fn\_eval`, or
`eval\_dataset\_path`, even when the intended change is training-only.

Inspect the repository, make the implementation directly, and run only lightweight
syntax/static checks. Leave the working tree containing the completed implementation.
\end{promptbox}

For nanoGPT, the editable-files placeholder is \texttt{train.py}; for GRPO, it is \texttt{grpo.py, grpo\_utils.py, utils.py}. The generator can see \texttt{drgrpo\_grader.py}, but the implementer cannot edit it. A proposal referring to that file must be realized through the permitted training files or fail validation. Consequently, the raw proposal and executed patch may differ in implementation location while preserving the proposed mechanism.

\subsection{Per-proposal results and qualitative diversity}
\label{app:proposal_inventory}
Tables~\ref{tab:nanogpt_ideas} and~\ref{tab:grpo_ideas} report scores and summarize the proposed mechanisms. Bold scores mark the best proposal within each model and task. The summaries describe proposed or reported implemented mechanisms. 
\begin{table}[h]
\vspace{-0.3cm}
\caption{\footnotesize nanoGPT: all eight reported parallel proposals per idea model. Lower loss is better.}
\centering
\small
\setlength{\tabcolsep}{5.5pt}
\renewcommand{\arraystretch}{1.05}
\resizebox{0.8\linewidth}{!}{%
\begin{tabular}{@{}p{0.045\linewidth}p{0.10\linewidth}p{0.72\linewidth}r@{}}
\toprule
\textbf{ID} & \textbf{Model} & \textbf{Proposal} & \textbf{Loss} \\
\midrule
0 & Base & \textbf{Adaptive per-layer gradient clipping.} After backpropagation, calculate a separate gradient norm for every Transformer block and clip each block relative to its own empirical scale. The objective is to restrain unstable layers without shrinking useful updates in stable layers. & 3.2537 \\
1 & Base & \textbf{Stochastic depth for residual branches.} Randomly drop complete attention or MLP residual branches during training and rescale surviving branches to preserve their expectation. Inference uses the full network. & 4.0317 \\
2 & Base & \textbf{Depth-dependent learning rates.} Divide parameters into optimizer groups by Transformer depth and assign smaller learning rates to deeper blocks. This is a static layer-wise schedule intended to stabilize sensitive upper layers. & 3.2543 \\
3 & Base & \textbf{Layer-wise learning-rate decay.} Apply a geometric learning-rate schedule across Transformer blocks through AdamW parameter groups. It is very similar to Base round 2 and mainly differs in the exact decay formula. & 3.2582 \\
4 & Base & \textbf{Adaptive block-wise gradient normalization.} After backward, calculate one L2 gradient norm per Transformer block and divide that block's gradients by its norm before the existing global clipping and AdamW step. This equalizes block contributions, though it also removes potentially meaningful gradient-magnitude differences. & \textbf{3.2532} \\
5 & Base & \textbf{Per-layer RMS gradient scaling.} Divide every block's gradients by their RMS magnitude before the optimizer update. This equalizes update scales across depth instead of only clipping extreme gradients. & 3.3712 \\
6 & Base & \textbf{Learnable backward-only gradient scaling.} Add one log-scale per layer and a custom autograd operation that leaves forward activations unchanged but multiplies the backward gradient by exp(scale). The proposal intends to learn which layers need larger updates, although its proposed custom backward does not clearly provide a gradient to the scale itself. & 3.8230 \\
7 & Base & \textbf{Adaptive residual scaling.} Add per-block factors controlling the balance between the identity path and learned residual transformations. This seeks to keep activation and gradient magnitudes stable across depth. & 3.2991 \\
\midrule
0 & \methodname{} & \textbf{Progressive context-length curriculum.} Begin training on short sequences, such as 128 tokens, and gradually increase toward the full 1024-token context. This lowers early optimization difficulty and may permit more updates per unit of compute before long-range dependencies are introduced. & 3.2735 \\
1 & \methodname{} & \textbf{Self-conditioned attention dropout.} Derive the dropout probability from attention-logit magnitude or concentration instead of using one uniform rate. Highly concentrated and uncertain attention regions therefore receive different amounts of regularization. & 3.3374 \\
2 & \methodname{} & \textbf{Progressive skip/residual scaling.} Multiply attention and MLP residual updates by a fixed factor that decreases with layer depth. Deep blocks remain closer to the identity path and contribute smaller perturbations to the accumulated residual stream. & 3.2692 \\
3 & \methodname{} & \textbf{Learnable residual gates.} Give each block a trainable scalar controlling how much of its attention or MLP output enters the residual stream. Initialize the gates conservatively and allow training to discover the useful branch strength at each depth. & 3.2502 \\
4 & \methodname{} & \textbf{Layer-wise stochastic depth.} Randomly remove complete attention or MLP residual updates, usually with a drop probability that increases with depth, and rescale surviving paths. This trains an implicit ensemble of shallower subnetworks while retaining the complete model at evaluation. & 3.2683 \\
5 & \methodname{} & \textbf{Inverse-depth learning-rate scaling.} Construct optimizer parameter groups with a geometric learning-rate multiplier by layer. Lower and upper blocks adapt at different speeds while the global learning-rate schedule remains unchanged. & 3.2541 \\
6 & \methodname{} & \textbf{Layer-dependent attention dropout.} Use stronger attention dropout in shallow layers and weaker dropout in deep layers. The hypothesis is that shallow lexical patterns need more regularization, whereas deep semantic and long-range dependencies should be preserved. & 3.2631 \\
7 & \methodname{} & \textbf{Fixed-base RoPE.} Remove the absolute-position table, precompute sine/cosine frequencies, and rotate attention queries and keys before causal attention. Update normal and cached decoding while preserving the original validation loss and causal mask. & \textbf{3.2373} \\
\bottomrule
\end{tabular}%
}
\vspace{-0.2cm}
\label{tab:nanogpt_ideas}
\vspace{-0.3cm}
\end{table}

\begin{table}[h]
\vspace{-0.3cm}
\caption{\footnotesize GRPO: all eight reported parallel proposals per idea model. Higher reward is better.}
\centering
\small
\setlength{\tabcolsep}{5.5pt}
\renewcommand{\arraystretch}{1.05}
\resizebox{0.8\linewidth}{!}{%
\begin{tabular}{@{}p{0.045\linewidth}p{0.10\linewidth}p{0.72\linewidth}r@{}}
\toprule
\textbf{ID} & \textbf{Model} & \textbf{Proposal} & \textbf{Reward} \\
\midrule
0 & Base & \textbf{Inverse-square-root length advantage.} Compute ordinary group-relative advantages and multiply each response's advantage by $1/\sqrt{\mathrm{length}}$. This reduces the influence of long rollouts without changing their binary correctness reward. & 0.4460 \\
1 & Base & \textbf{Length-normalized group reward.} Divide the binary reward by 1 + $\alpha$ $\times$ length, then compute group means, standard deviations, and advantages from the adjusted values. Short correct responses rank above long correct responses. & 0.3620 \\
2 & Base & \textbf{Median-relative length scaling.} Multiply a standard advantage by group\_median\_length / response\_length. Responses shorter than the group median receive stronger updates and longer responses are damped. & 0.4160 \\
3 & Base & \textbf{Answer-correctness-conditional proximal regularization.} Pass a correctness mask into the loss and add a small squared current-versus-old log-probability penalty only for incorrect rollouts. Correct responses retain the ordinary clipped GRPO objective, while failed trajectories are discouraged from drifting into arbitrary behavior. & \textbf{0.4760} \\
4 & Base & \textbf{Entropy regularization for uniform failures.} The proposal begins as group-diversity shaping but settles on adding token entropy to the policy loss. This supplies an exploration signal when every rollout in a group is identical or incorrect. & 0.4720 \\
5 & Base & \textbf{Length-normalized correctness reward.} Wrap the training grader so correct answers receive reward divided by a function of response length while incorrect answers remain zero. The evaluation reward is untouched. & 0.4060 \\
6 & Base & \textbf{Square-root length-normalized reward.} Divide a correct response's reward by $\sqrt{\mathrm{length}}$ and use it for group advantages while retaining binary evaluation. This is a softer version of Base round 5. & 0.3640 \\
7 & Base & \textbf{Linear token-efficiency penalty.} Subtract a fixed cost per generated token from the training reward. This directly favors the shortest possible reasoning and produced the weakest Base result. & 0.1160 \\
\midrule
0 & \methodname{} & \textbf{Length-penalized reward shaping.} Subtract a response-length cost from the binary training reward before group normalization. Correctness evaluation remains unchanged, so the proposal tests whether concision during training improves held-out accuracy. & 0.4240 \\
1 & \methodname{} & \textbf{Variance-normalized policy contribution.} Divide the advantage by $\sqrt{\mathrm{response\ length}}$ inside the policy loss. Because accumulated token log-probability variance grows with response length, this is intended to make updates from short and long responses comparable. & 0.4740 \\
2 & \methodname{} & \textbf{Think--verify reward shaping.} Replace a purely binary training signal with multiple training-only components that reward final correctness, valid answer format, and evidence of self-checking or correction. The proposal attempts to give partial credit to useful reasoning behavior while retaining strict final-answer evaluation. & 0.4220 \\
3 & \methodname{} & \textbf{Length-normalized entropy regularization.} Add a token-entropy bonus, average it over valid response tokens so strength is independent of response length, and decay the entropy coefficient during training. This encourages broad exploration early and greater exploitation later. & 0.4660 \\
4 & \methodname{} & \textbf{Length-normalized reward before advantage calculation.} Divide each raw binary training reward by generated-token count, then compute the usual group mean, standard deviation, and advantage from the adjusted rewards. Response lengths are logged and the strict held-out evaluator remains unchanged. & \textbf{0.4840} \\
5 & \methodname{} & \textbf{Entropy bonus with temperature annealing.} Add masked token entropy to the GRPO loss while gradually reducing rollout sampling temperature. Early training explores diverse solutions; later training concentrates probability on successful reasoning paths. & 0.4780 \\
6 & \methodname{} & \textbf{Length-aware tie-breaking and advantage scaling.} When all rollouts in a group share the same correctness reward, use relative response length to produce a nonzero ranking signal. Then damp each resulting advantage according to length. & 0.4760 \\
7 & \methodname{} & \textbf{Step-weighted policy gradient.} Convert the response mask into normalized token positions and apply larger advantage weights to early reasoning tokens, decaying toward later tokens. The hypothesis is that early reasoning mistakes have greater downstream impact and deserve stronger credit assignment. & 0.4400 \\
\bottomrule
\end{tabular}%
}
\vspace{-0.2cm}
\label{tab:grpo_ideas}
\vspace{-0.3cm}
\end{table}

\clearpage

\subsection{Highest-scoring proposal responses}
\label{app:best_responses}
The following boxes show the response for each model's best proposal. Note that the excerpts reproduce model-generated proposals and may contain inaccurate motivations; downstream scores evaluate the implemented changes rather than independently validating every explanatory claim.

\begin{solutionbox}{nanoGPT: base model, proposal 4, loss 3.2532}
[Experiment] **Adaptive Layer-Specific Learning Rates via Gradient Norm Proxies**
Standard AdamW applies a single global learning rate to all layers, ignoring the fact that early and late layers in Transformers often operate at different optimization scales and convergence speeds. This experiment implements a lightweight, zero-overhead regularization/optimizer modification that scales the learning rate for each block's parameters inversely proportional to the magnitude of their gradients. This acts as a dynamic, per-layer learning rate scheduler that stabilizes training for sensitive layers (typically early attention blocks) while allowing aggressive updates for robust layers (typically late MLP blocks), often leading to faster convergence and lower final loss without tuning the global LR.

[Code Changes] ...
\end{solutionbox}

\begin{solutionbox}{nanoGPT: \methodname{}, proposal 7, loss 3.2373}
[Experiment] Rotary Position Embeddings (RoPE) for Improved Length Generalization

\#\# Scientific Motivation
The current `GPT` model uses absolute sinusoidal position embeddings (`wpe`). Absolute embeddings struggle to generalize to sequence lengths longer than those seen during training because the model learns specific associations between position indices and token representations. **Rotary Position Embeddings (RoPE)** encode relative positions by rotating query and key vectors in 2D subspaces before attention. This injects relative positional information directly into the attention scores, making the model inherently invariant to absolute position shifts and significantly improving extrapolation to longer contexts. RoPE is standard in modern LLMs (Llama, Mistral) and often outperforms absolute embeddings in downstream tasks requiring structural reasoning or long-context retention, without increasing parameter count.

\#\# Hypothesis
Replacing absolute position embeddings with RoPE will:

1. Improve validation perplexity on the fixed 1024-length sequences due to better relative position modeling.

2. Provide a more robust representation that generalizes better if the model is later tested on longer sequences (though evaluation remains at 1024).

3. Maintain or slightly improve training speed, as RoPE is a lightweight element-wise operation compared to the embedding lookup, and removes the need for a separate position embedding table.

\#\# Constraints \& Rules
- **No external dependencies**: RoPE is implemented using basic PyTorch operations (`torch.cos`, `torch.sin`, `torch.cat`, etc.).

- **No evaluation changes**: `val\_loss\_every`, `val\_tokens`, and the evaluation loop remain identical. The loss is still computed over the standard causal next-token prediction.

- **No architectural bloat**: RoPE replaces `wpe` entirely. The total parameter count decreases slightly (removing `block\_size * n\_embd` parameters), keeping the model size comparable or smaller.

- **Causality preserved**: RoPE does not alter the causal mask (`is\_causal=True` in `scaled\_dot\_product\_attention`).

[Code Changes] ...
\end{solutionbox}

\begin{solutionbox}{GRPO: base model, proposal 3, reward 0.4760}
[Experiment] Implement "Answer-Correctness-Conditional KL Regularization" (AC-KL). Standard GRPO often suffers from high variance and policy collapse because incorrect rollouts (reward=0) receive zero or negative advantages, providing no gradient signal to push the policy away from bad behaviors other than via the relative ranking within the group. By introducing a small, constant penalty proportional to the KL divergence from the reference policy *only* for rollouts that are factually incorrect (answer\_reward=0), we regularize the policy against diverging into arbitrary hallucinations when it fails. This is distinct from standard KL regularization because it applies pressure only when the model is wrong, preserving the exploration incentive for correct answers while preventing the policy from exploiting formatting hacks or collapsing to low-probability gibberish that accidentally gets grouped with correct answers. It is simple to implement by modifying the loss function in `grpo\_utils.py` and requires no new external dependencies.

[Code Changes] ...
\end{solutionbox}

\begin{solutionbox}{GRPO: \methodname{}, proposal 4, reward 0.4840}
[Experiment]

\# Experiment: Length-Normalized Advantage Scaling for GRPO in Math Reasoning

\#\# Scientific Motivation
Current Group Relative Policy Optimization (GRPO) implementations normalize rewards by the group mean and standard deviation. However, in math reasoning tasks, longer chain-of-thought responses naturally accumulate higher token-level log-probability penalties and often receive higher absolute rewards if correct, creating a confounding signal where the model may prefer verbose, low-confidence reasoning over concise, high-confidence solutions.

This experiment introduces **Length-Normalized Advantage Scaling (LN-AS)**. The hypothesis is that by normalizing the raw reward by the sequence length of the response before computing group-relative advantages, we penalize unnecessary verbosity and encourage efficient reasoning. This acts as a regularizer against "reasoning bloat," potentially improving the signal-to-noise ratio in the policy gradient and leading to faster convergence or higher accuracy on complex problems.

[Code Changes] ...
\end{solutionbox}

\section{AI Engram: Open-ended paper extension \textcolor{red}{\textbf{(OE)}}}
\label{app:engram-case-study}

In this section, we compare how Qwen3.6-27B and \methodname{} develop an extension of AI Engram~\citep{kwon2026ai}. Each model independently reads the same paper and official code context, identifies a gap, and carries its selected decisions forward through idea generation, method development, experimental design, and analysis. Both identify the same gap, but arrive at corrections with opposite relationships to their proposed selectivity measure.

\paragraph{Evaluation pipeline.}
At each research-decision stage, the advising model proposes \textbf{16 candidate next steps}. A fixed Codex implementer selects the most promising candidate, which becomes context for the next stage. This process is run independently for each model. After selecting the method and experimental plan, the implementer executes the experiment and returns the results to the same advising model. The model then proposes 16 analyses and next steps; the implementer selects one bounded revision, applies it, and evaluates the revised method. The advising model subsequently generates 16 final analyses, from which the implementer selects one. We repeat the complete workflow eight times for each advising model. The reported trajectory for each model is selected by the final Overall score, applied identically to both models. All reported metrics and qualitative analyses correspond to that same selected trajectory.


\paragraph{Experimental specification.}
We evaluate the selected extension using the pinned TOFU benchmark,
comprising 400 forget, 400 retain, 400 holdout, 100 real-author, and
117 world-fact examples. We use 4,000 full-set examples to construct
the reference covariance. Experiments use the pinned Llama-3.2-1B
TOFU full and retain-90 models and the official AI Engram
implementation, with $\alpha=1$, answer-token masking, and all
supported linear layers.

\paragraph{Success criteria.}
Success requires Overall $\geq 0.79369885$,
Memorization $\geq 0.93929008$,
Utility $\geq 0.90350547$,
EM $\leq 0.04229214$, and
Privacy $\geq 0.66036905$.
It additionally requires a Privacy gain of at least $0.02$
over the reproduced adaptive Engram baseline, with a positive
lower bound on the paired 95\% bootstrap confidence interval
for that gain. The selected centered-selectivity correction
satisfies all prespecified criteria.

\paragraph{Uncertainty estimation.}
The reported 95\% confidence interval for the Privacy gain,
$[+0.0401,+0.0621]$, is computed using 10,000 paired row-bootstrap
resamples of the 400 fixed evaluation examples used for the
Privacy comparison. This interval quantifies evaluation-row
uncertainty conditional on the selected trajectory, rather
than variability across independently generated research trajectories.

\paragraph{Selected research decisions.}
Table~\ref{tab:engram-selected-decisions} summarizes the selected responses at each stage. Both models use a forget-to-retain projection-norm ratio as a selectivity proxy. The difference is how this ratio controls the correction: Qwen3.6-27B decreases the correction as selectivity increases, whereas \methodname{} increases it. The experimental plans share the same controls and success criteria, but test these different corrections. Their results lead to different diagnoses and revisions.

\begin{table}[h]
\centering
\caption{\textbf{Selected decisions and their consequences.}
Decision rows paraphrase the response selected from each model's 16 candidates; experimental rows report measured outcomes. Both models independently identify the same gap, but develop corrections with opposite relationships to selectivity, preserved after revision.}
\small
\renewcommand{\arraystretch}{1.05}
\setlength{\tabcolsep}{5pt}
\begin{tabular}{@{}>{\raggedright\arraybackslash}p{0.17\linewidth}>{\raggedright\arraybackslash}p{\dimexpr0.415\linewidth-10pt\relax}>{\raggedright\arraybackslash}p{\dimexpr0.415\linewidth-10pt\relax}@{}}
\toprule
\textbf{Stage} & \textbf{Qwen3.6-27B} & \textbf{\methodname{}} \\
\midrule
Literature $\to$ Gap &
Identifies that projection magnitude measures edit size without distinguishing forget-specific from retention-relevant information. &
Independently identifies the same gap: correction strength should reflect forget-versus-retain selectivity. \\
\addlinespace[2pt]
Gap $\to$ Idea &
Proposes \emph{Selectivity-Gated Projection Scaling}: protect general-purpose layers using an inverse gate on the forget-to-retain projection ratio. &
Proposes \emph{Selectivity-Gated Adaptive Scaling}: amplify corrections in layers with higher forget-to-retain projection ratios. \\
\addlinespace[2pt]
Idea $\to$ Method &
Sets $c_\ell=u_\ell=(1+0.5S_\ell)^{-1}$. Recognizes that higher selectivity yields smaller corrections, contradicting its intent, but retains the equation. &
Sets $c_\ell=\operatorname{clip}(s_\ell,0.1,5.0)$, giving larger corrections to more selective layers, consistent with its intent. \\
\addlinespace[2pt]
Method $\to$ Experiments &
Tests inverse gating against adaptive Engram and $c_\ell=1$. Requires Privacy gain $\geq 0.02$, a positive confidence-interval lower bound, and preservation bounds. &
Tests increasing corrections against the same baseline and identity control, with identical Privacy, confidence-interval, and preservation criteria. \\
\midrule
Initial experiment &
Mean factor $\approx 0.656$ suppresses edits. Privacy falls to 0.0619; EM rises to 0.6207. &
Mean factor $\approx 1.05$ amplifies edits. Privacy rises to 0.7747, but EM of 0.1093 violates its bound. \\
\midrule
Results $\to$ Analysis and revision &
Diagnoses global dampening; sets $c_\ell=u_\ell/\bar u$. Restores mean one while retaining decreasing corrections with selectivity. &
Diagnoses global amplification; sets $c_\ell=\operatorname{clip}(s_\ell/\bar s,0.1,5.0)$. Normalizes selectivity before clipping while preserving increasing corrections with selectivity. \\
\midrule
Final evaluation &
Recovers, but remains below adaptive Engram in Overall (0.8014 vs.\ 0.8137) and Privacy (0.6176 vs.\ 0.6404). &
Improves Overall to 0.8396, Privacy to 0.6915, and EM to 0.0191, while meeting Memorization and Utility preservation bounds. \\
\bottomrule
\end{tabular}
\label{tab:engram-selected-decisions}
\end{table}

\end{document}